\documentclass[10pt,twocolumn,letterpaper]{article}

\usepackage[pagenumbers]{cvpr} % To force page numbers, e.g. for an arXiv version

\definecolor{cvprblue}{rgb}{0.21,0.49,0.74}
\usepackage[pagebackref,breaklinks,colorlinks,allcolors=cvprblue]{hyperref}

\def\confName{CVPR}
\def\confYear{2027}

\usepackage{booktabs}

\usepackage{pifont}
\usepackage{multirow}
\usepackage{graphicx}
\usepackage{threeparttable}
\usepackage{siunitx}
\usepackage{subcaption}
\usepackage{tabularx}
\usepackage{makecell}
\usepackage{array}

\title{EVHW: An RGB-Event Dataset and Benchmark for Roadside Highway Perception Across Lighting Conditions}

\author{
Haidong Wang$^{1}$ \quad
Weipeng Hu$^{1}$ \quad
Hengxing Cai$^{1}$ \quad
Junzhou Chen$^{1}$ \\
Kaifeng Lin$^{2}$ \quad
Xiying Li$^{1}$ \quad
Xiaogang Xiong$^{2}$ \quad
Renxin Zhong$^{1}$ \\
$^{1}$Sun Yat-sen University \quad
$^{2}$Harbin Institute of Technology \\
}

\begin{document}
\maketitle
\begin{abstract}
% Nighttime highway vehicle detection is susceptible to factors such as low illumination, the absence of road lighting, and strong headlight glare, resulting in substantial degradation of vehicle features in RGB images. With their high temporal resolution and high dynamic range, event cameras can capture vehicle subtle motion, edges, and lighting changes, thereby providing complementary information for nighttime traffic perception. However, existing datasets still lack a systematic benchmark designed for real-world fixed-view highway scenarios that simultaneously includes paired RGB-Event data and evaluation under unlit nighttime conditions. To fill this gap, we present EVHW, a real-world fixed-view highway RGB-Event dataset for vehicle detection. EVHW covers five representative operating conditions, including sparse and dense daytime conditions, dusk, nighttime with road lighting, and nighttime without road lighting. We further establish the \textcolor{red}{All-Scenario Test and Night-Dark Test} and systematically evaluate RGB-only, Event-only, and RGB-Event fusion methods. Experimental results show that RGB methods perform well in conventional scenarios but exhibit substantial performance degradation in unseen Night-Dark scenes. In contrast, Event methods retain substantially greater detection capability and demonstrate stronger cross-scene robustness under nighttime conditions. Existing fusion methods have not yet fully exploited the complementary advantages of the two modalities.
Roadside highway vehicle perception requires continuous monitoring across daytime and nighttime conditions. When road lighting is absent, poorly visible vehicle bodies, severe headlight glare, and high-speed motion challenge conventional RGB-based vehicle detection. While event cameras offer high dynamic range and microsecond temporal resolution, existing traffic datasets primarily focus on vehicle-mounted perception or urban roadside monitoring. Real-world benchmarks combining paired RGB-Event sensing, fixed highway viewpoints, and coverage of both lit and unlit nighttime conditions remain limited. To bridge this gap, we present EVHW, a paired roadside RGB-Event dataset and benchmark, collected on two highways in urban and mountainous environments. EVHW  covers five operating conditions, including daytime, dusk, and nighttime with and without road lighting. Extensive evaluations across RGB, Event, and multimodal baselines show that while conventional detectors degrade severely in unlit scenes, event-based models achieve remarkable accuracy and cross-site transferability by capturing clean, motion-focused dynamics. The evaluated RGB-Event fusion baselines exhibit wide performance variance across architectures and have yet to consistently surpass the strongest uni-modal models, indicating that further architectural advances are needed to fully unlock dual-modality complementarity. EVHW establishes a testbed for studying illumination robustness, cross-site generalization, and reliable multimodal fusion for roadside highway perception. Dataset is avaliable at: \url{https://haidongwang96.github.io/evhw/}

\end{abstract} 
\section{Introduction}
\label{sec:intro}

\begin{figure}[thbp]
    \centering
    \includegraphics[width=\linewidth]{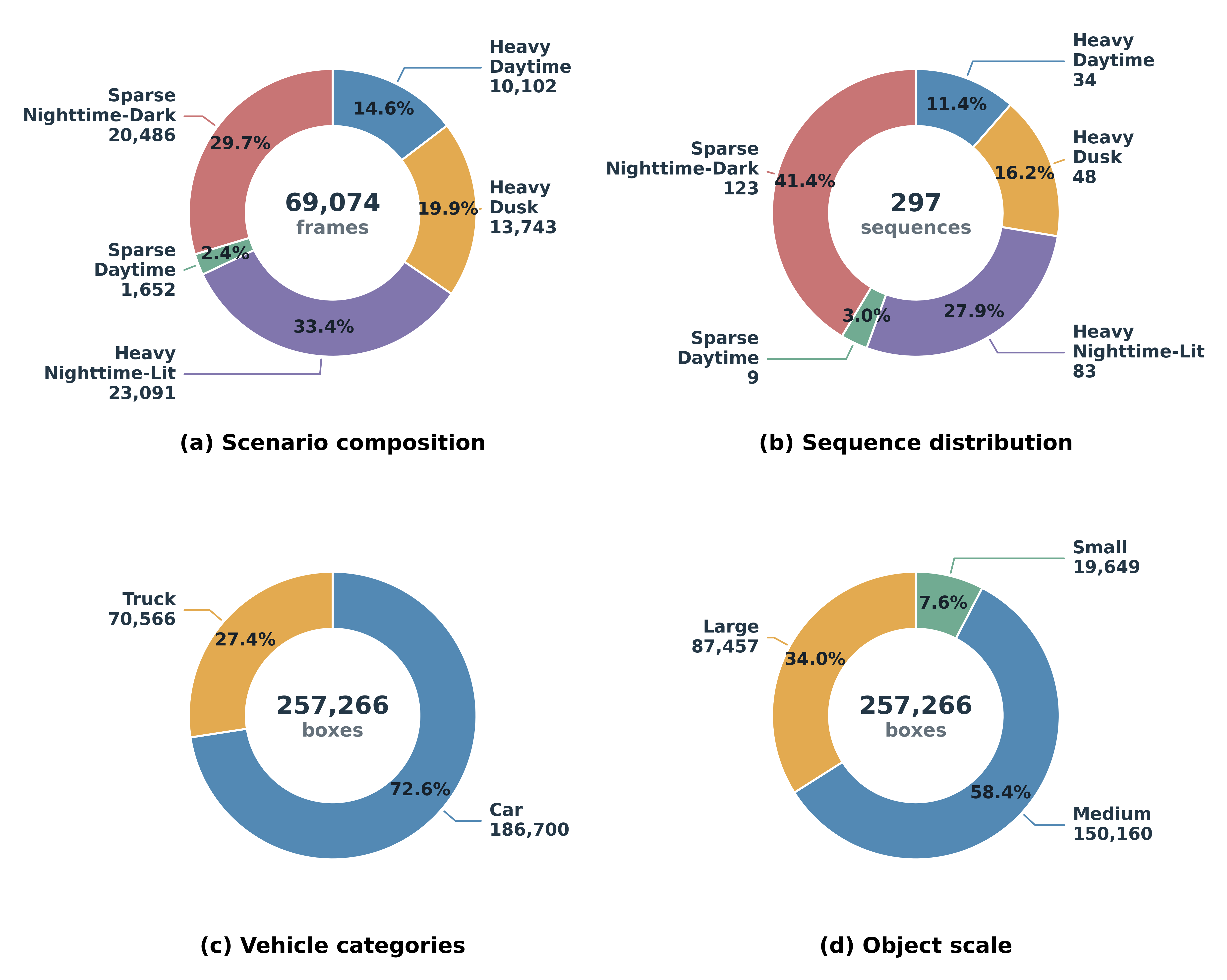}
    \caption{EVHW dataset composition. (a) RGB frames and (b) sequences by operating scenario. (c) Annotated bounding boxes by vehicle class and (d) object scale.}
    \label{fig:overview}
    \vspace{-2mm}
\end{figure}

Reliable roadside vehicle perception is essential for continuous highway traffic monitoring, supporting traffic-state estimation, vehicle tracking, and incident detection. Maintaining this reliability across daytime and nighttime conditions is particularly challenging when road lighting is absent. Under such unlit nighttime conditions, standard RGB cameras suffer severe degradation. Without street lighting, vehicle bodies blend into the dark background, while intense headlights cause strong glare and reflections. These visibility issues, combined with high vehicle speeds, make accurate and timely detection particularly difficult for conventional vision systems~\cite{Cui2025PEODAP, cress2024tumtraf, liu2025beyond}. Therefore, evaluating multimodal roadside perception under both lit and unlit highway conditions is critical for building dependable intelligent transportation systems (ITS).

\begin{figure*}[thbp]
    \centering
    \setlength{\tabcolsep}{1pt} % 控制图片之间的水平间距
    \renewcommand{\arraystretch}{0.1} % 控制两行之间的垂直间距

    \begin{tabular}{cccc}
        % 第一行：RGB images
        \includegraphics[width=0.24\textwidth]{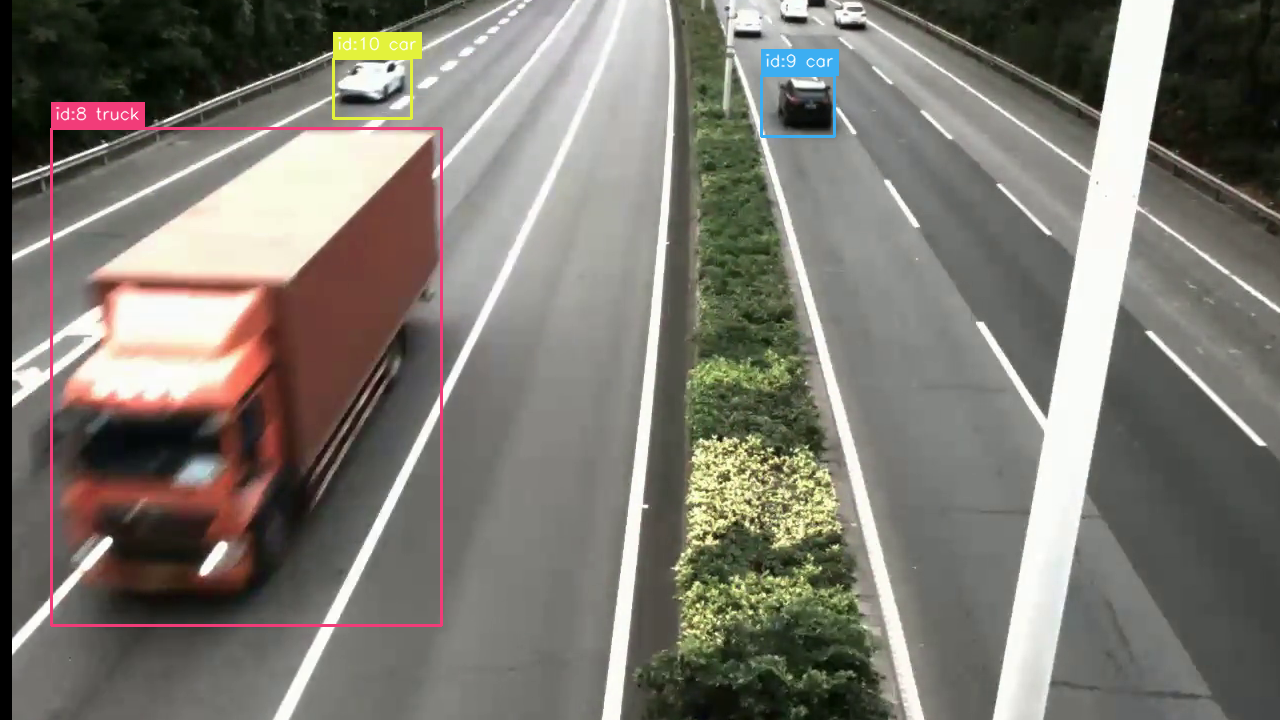} &
        \includegraphics[width=0.24\textwidth]{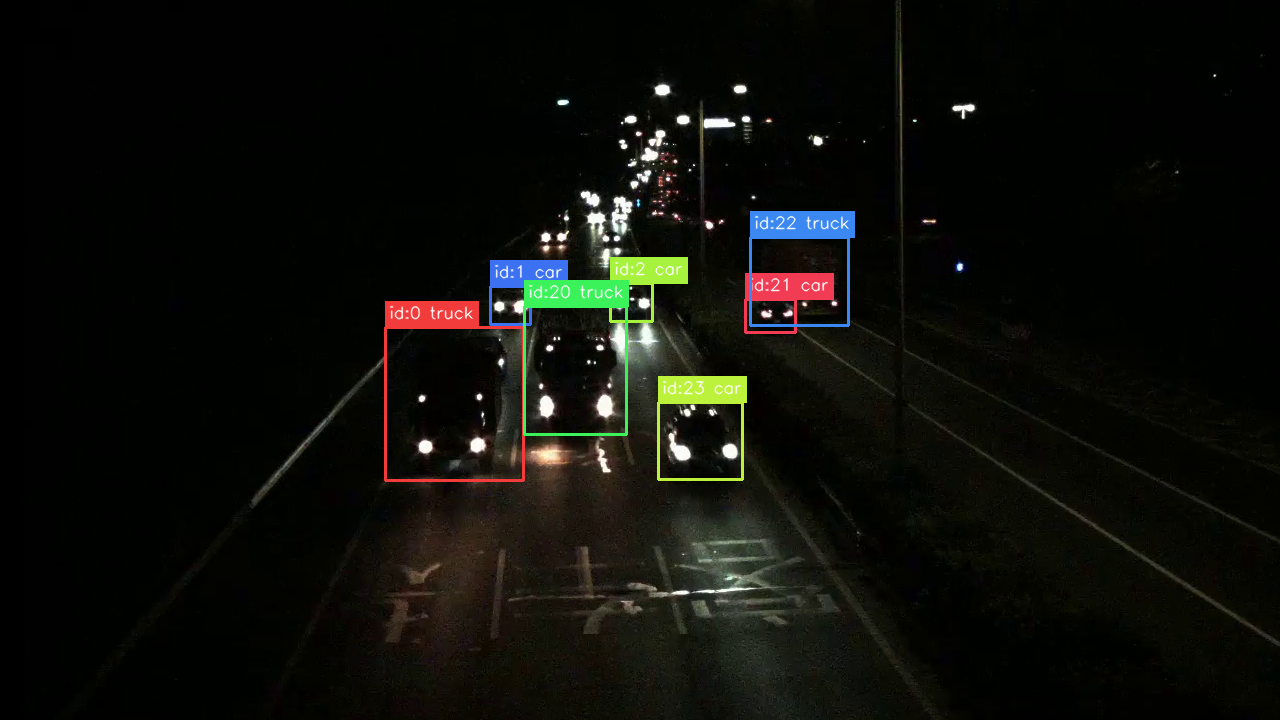} &
        \includegraphics[width=0.24\textwidth]{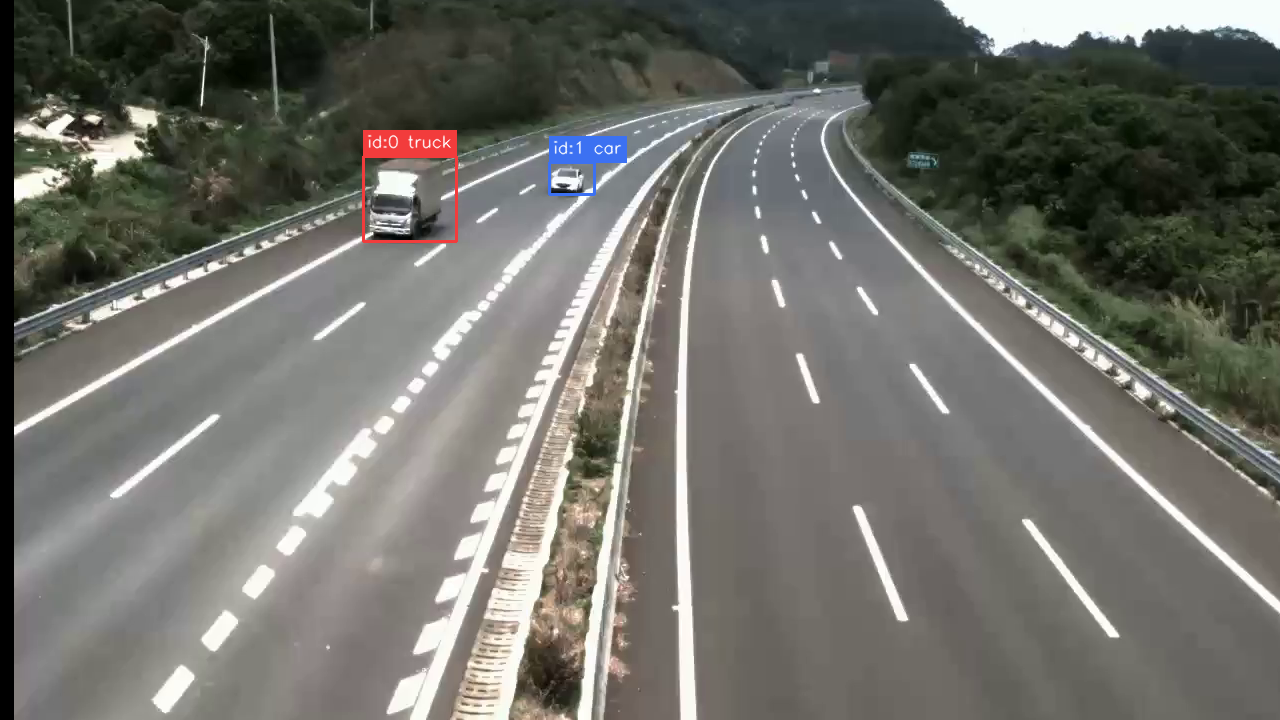} &
        \includegraphics[width=0.24\textwidth]{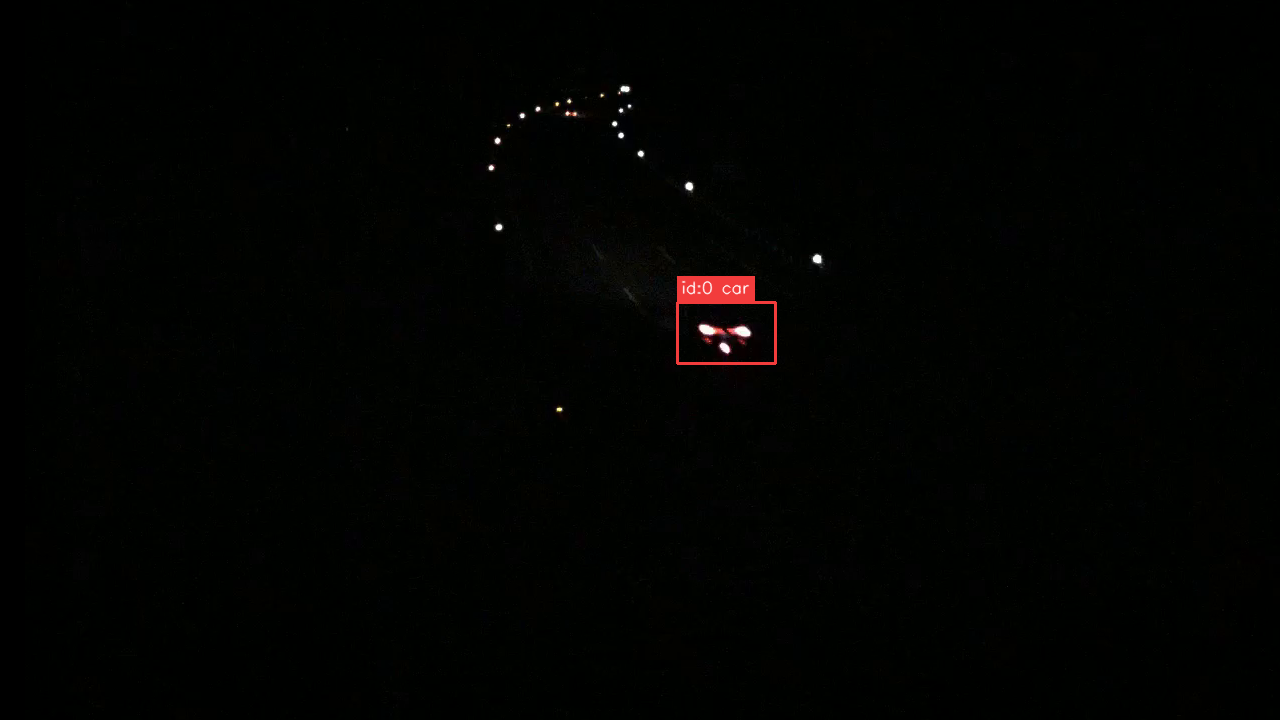}
        \\

        % 第二行：Event images
        \includegraphics[width=0.24\textwidth]{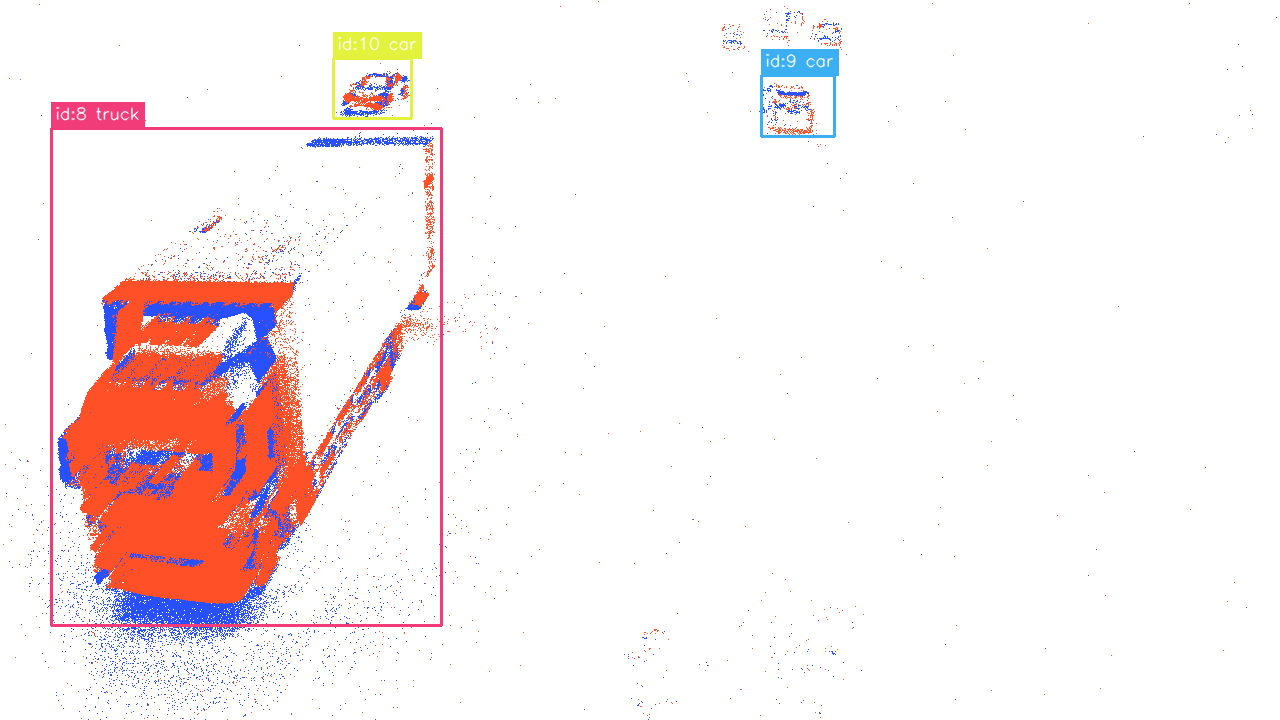} &
        \includegraphics[width=0.24\textwidth]{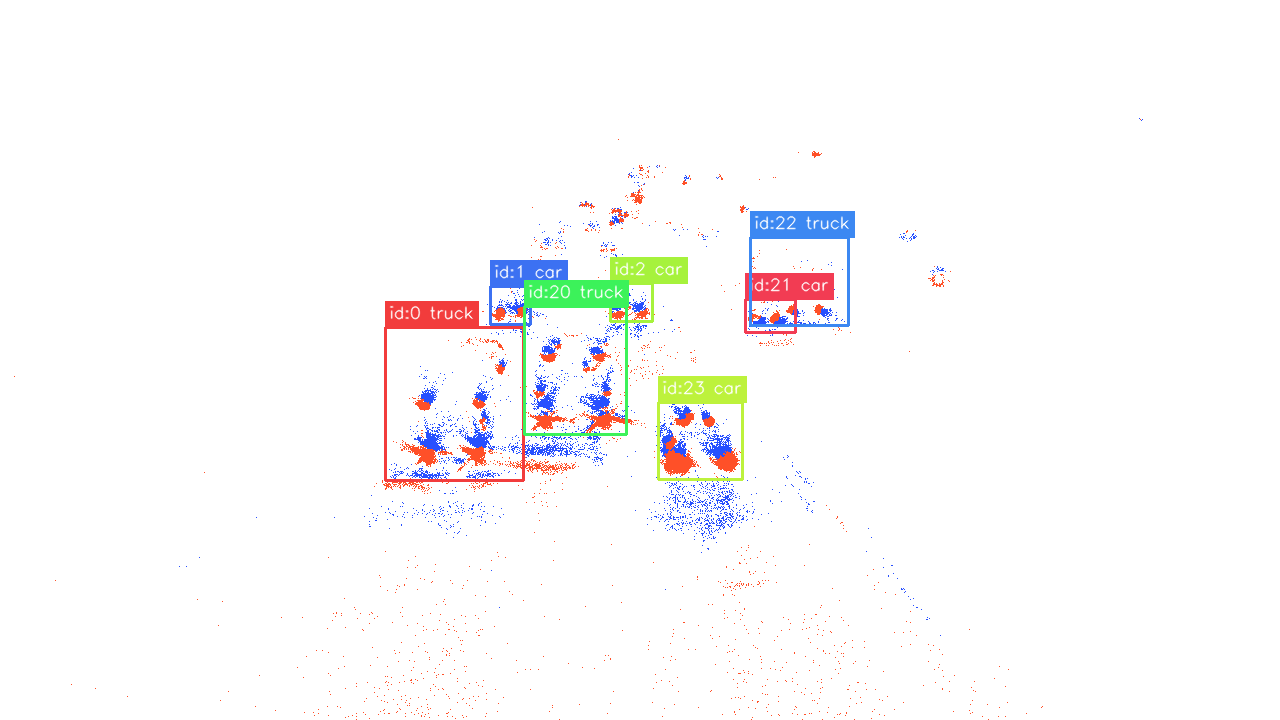} &
        \includegraphics[width=0.24\textwidth]{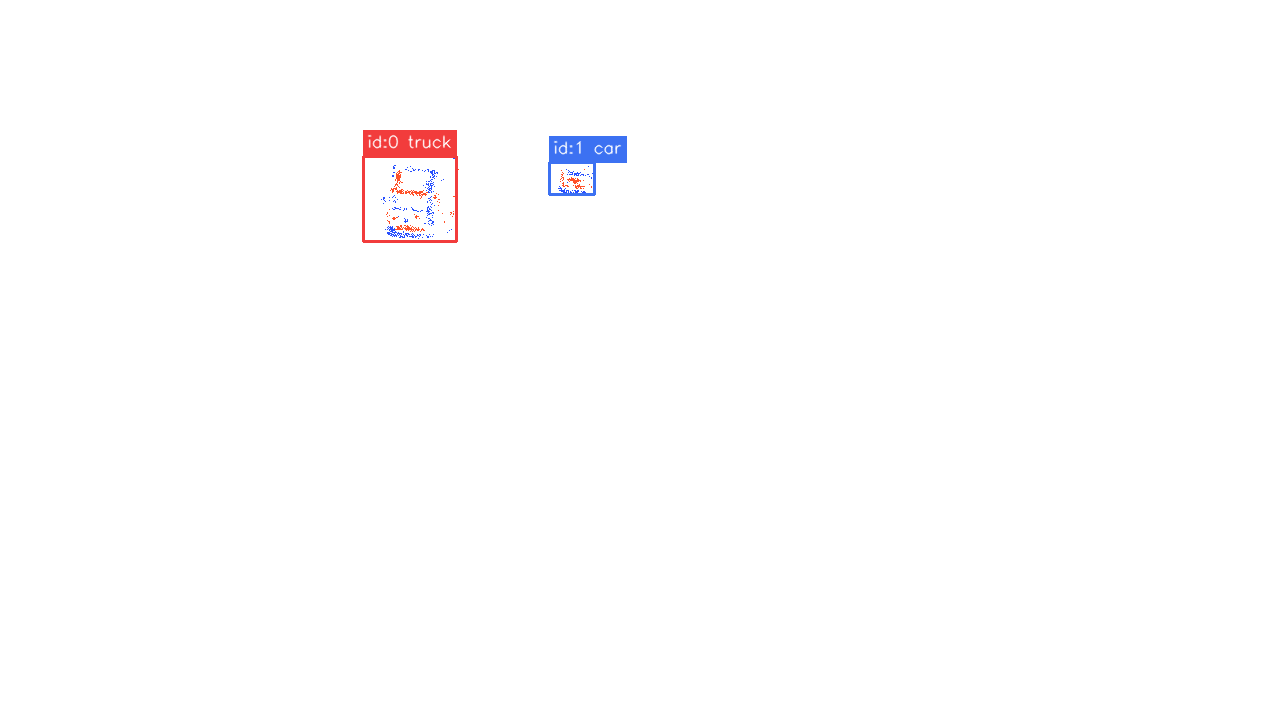} &
        \includegraphics[width=0.24\textwidth]{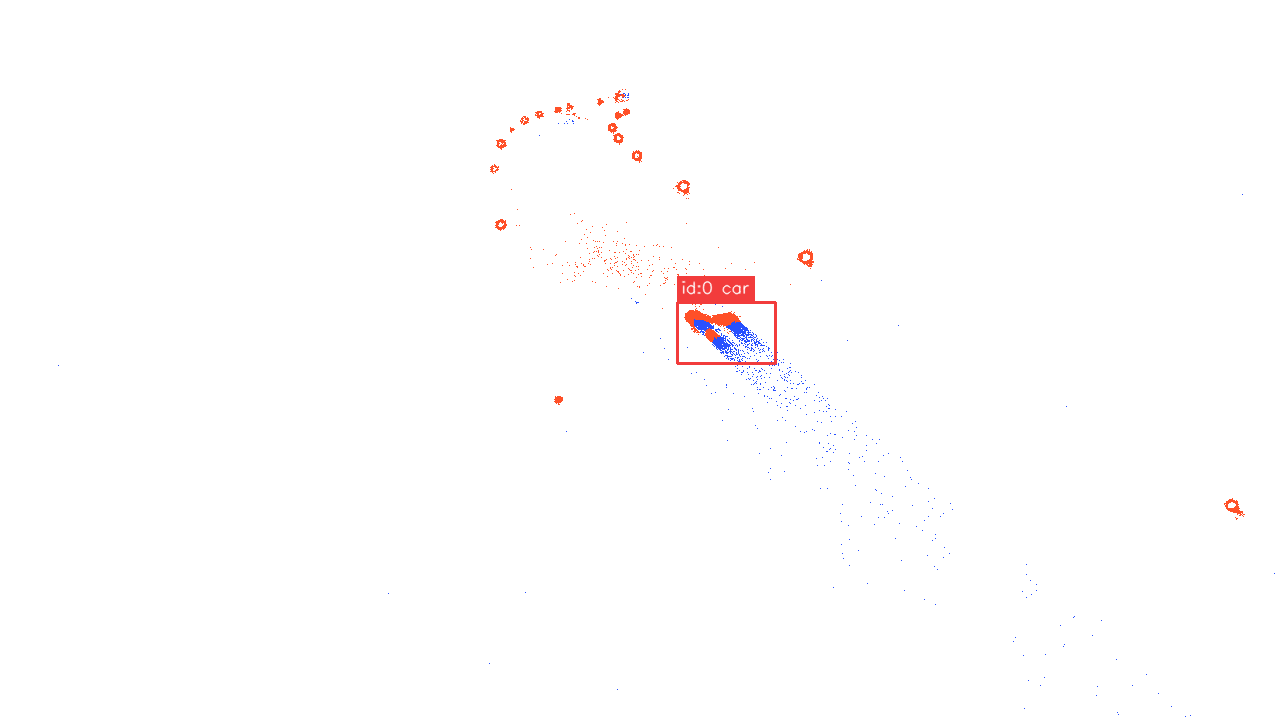}
        \\[-1mm]

        % 每一列的场景名称
        \small (a) Longda Daytime &
        \small (b) Longda Nighttime-Lit &
        \small (c) Shaohui Daytime &
        \small (d) Shaohui Nighttime-Dark
    \end{tabular}

    \vspace{-2mm}

    \caption{Representative paired RGB and event samples from EVHW under four fixed-view highway conditions: (a) Longda Daytime, (b) Longda Nighttime-Lit, (c) Shaohui Daytime, and (d) Shaohui Nighttime-Dark. The first row shows RGB images, while the second shows binary polarity images generated from the corresponding event streams over a 50\,ms temporal window for visualization only. The colored bounding boxes indicate the vehicle annotations provided by the dataset, and the associated numbers denote the corresponding track IDs. 
    % These examples illustrate the complementary appearance and motion-sensitive information provided by the two modalities under different traffic densities and illumination conditions.
    }
    \label{fig:rgb_event_samples}
\end{figure*}

Event cameras provide complementary sensing characteristics to address these visual limitations~\cite{gallego2022event}. Unlike conventional frame-based cameras, event cameras asynchronously capture pixel-level brightness changes with high temporal resolution and high dynamic range. Vehicle motion, reflective structures, and high-speed maneuvers can therefore remain observable under extreme illumination changes and headlight glare. For roadside monitoring, the absence of camera ego-motion further keeps event responses concentrated around moving traffic participants. However, the reliability of event-based detection and RGBEvent fusion under real-world unlit highway conditions remains insufficiently characterized. When road lighting is entirely absent, the ambient events triggered by vehicle body contours largely disappear, leaving only highly sparse responses generated by direct headlights and road reflections. This raises a fundamental challenge of whether existing detectors can reliably localize vehicles from such sparse cues, and how multimodal fusion architectures should handle the severe reliability mismatch when RGB appearance becomes severely degraded.

Addressing these questions requires real-world benchmarks that capture paired RGB-Event observations across diverse illumination conditions. While existing traffic datasets have advanced both vehicle-mounted and fixed-view perception~\cite{gehrig2021dsec, detournemire2020large,peng2024cosec,Cui2025PEODAP}, fixed-view highway environments remain largely unaddressed, particularly under the critical contrast between lit and unlit nighttime conditions~\cite{verma2024etram,cress2024tumtraf,Zhuang2026DRTD}. This fundamental gap leaves the research community unable to evaluate how reliably single-modality and multimodal fusion methods perform when confronted with extreme illumination disparities, severe headlight glare, and high-speed motion. A dedicated benchmark combining synchronized dual-modal sensing, diverse operational highway scenarios, and explicit evaluation protocols for unlit environments is therefore indispensable to investigate modality reliability and cross-domain generalization.

To bridge this critical gap, we introduce EVHW, a real-world paired RGB-Event benchmark specifically designed for fixed-view roadside highway perception. The dataset comprises 52 sessions and 297 continuous sequences, providing approximately 69K synchronized RGB frames, 257K annotated vehicle bounding boxes, and temporal tracking IDs across diverse highway environments. Crucially, EVHW captures a full spectrum of representative operating conditions, including dense and sparse daytime traffic, dusk transitions, and a systematic contrast between illuminated expressways and completely unlit nighttime highways. Building upon this dataset, we perform extensive evaluations across mainstream RGB-only, Event-only, and multimodal fusion methods to analyze modality reliability under severe illumination degradation.

The main contributions of this work are summarized as follows.
\begin{itemize}
    \item We present EVHW, a  real-world paired RGB-Event dataset for fixed-view roadside highway vehicle perception, covering daytime, dusk, and nighttime conditions with and without road lighting. Complete event streams, synchronized RGB frames, vehicle bounding boxes, and track IDs support multimodal detection and future temporal perception research.
    \item We perform comprehensive evaluations of RGB-only, Event-only, and multimodal fusion paradigms, analyzing the performance trade-offs across different illumination conditions, demonstrating the robustness of event signals under unlit environments, and identifying key limitations in current fusion models when handling degraded modalities.
\end{itemize}

\section{Related Work}

\begin{table*}[htbp]
\centering

\small
\caption{Comparison of EVHW with representative event-based traffic datasets.}
\begin{tabularx}{\textwidth}{@{}lllllX@{}}
\toprule
Dataset                                       & Perspective   &   Boxes   &   Event+RGB & Event Resolution & Main Contrast to EVHW \\
\midrule
DSEC~\cite{gehrig2021dsec}                               & ego-view     & 390k    & \ding{51} & 640 $*$ 480 &  Ego-view stereo driving data\\
CoSEC~\cite{peng2024cosec}                               & ego-view      &  -  & \ding{51} & 1280 $*$ 720 & All-day ego-view coaxial driving data \\
Gen1~\cite{detournemire2020large}                         & ego-view      & 255k & \ding{55} & 304 $*$ 240 & Low-resolution ego-view driving data\\
1 Megapixel~\cite{Perot2020LearningTD}                   & ego-view       & 25M & \ding{55} & 1280 $*$ 720 &  Large-scale ego-view automotive detection\\
PEOD~\cite{Cui2025PEODAP}                                 & ego-view      &  340K  & \ding{51} & 1280 $*$ 720 &  Ego-view under challenging conditions \\
eTraM~\cite{verma2024etram}                              & fixed-view      & 2M & \ding{55} & 1280 $*$ 720 & Event-only normal traffic monitoring \\
TUMTraf Event~\cite{cress2024tumtraf}                    & fixed-view    & 50K & \ding{51} & 640 $*$ 480 & Single-intersection traffic monitoring \\
DRTD~\cite{Zhuang2026DRTD}                                 & fixed-view      &  125K  & \ding{51} & 1280 $*$ 720 &  Urban roadside traffic with normal lighting variation\\
EVHW                                                  & fixed-view      & 257K & \ding{51} & 1280 $*$ 720 & -\\

\bottomrule
\end{tabularx}
\vspace{-3mm}

\label{tab:dataset-comparison}
\end{table*}

\subsection{Event-based Datasets}

Existing event-based datasets for autonomous driving and traffic perception can be broadly divided into ego-view and static-view settings. Most early datasets adopt an ego-view configuration, where the sensors are mounted on moving vehicles. MVSEC~\cite{zhu2018multivehicle} and DSEC~\cite{gehrig2021dsec} provide synchronized multimodal data for driving perception, while Gen1~\cite{detournemire2020large} and 1Mpx~\cite{Perot2020LearningTD} offer large-scale event annotations for object detection. CoSEC~\cite{peng2024cosec} further improves the spatial consistency between RGB and event modalities and supports all-day driving scenarios. Although these datasets have promoted the development of event-based detection, their continuously moving viewpoints introduce substantial background events and differ considerably from fixed roadside monitoring.
Static-view datasets are more closely related to traffic infrastructure applications. eTraM\cite{verma2024etram} provides large-scale event-only data for traffic participant detection under different illumination and weather conditions. TUMTraf Event~\cite{cress2024tumtraf} further introduces synchronized roadside RGB and event data and evaluates several multimodal fusion strategies. DRTD~\cite{Zhuang2026DRTD} provides spatially aligned roadside RGB-Event observations, but it primarily captures normal urban traffic and lacks challenging high-speed highway conditions across distinct road lighting states. Synthetic datasets, such as SEVD~\cite{aliminati2024sevd} and SEHN~\cite{wang2026sehn}, also provide controllable nighttime or adverse-condition data, but their simulated appearance and event distributions may differ from real deployments. More recently, PEOD~\cite{Cui2025PEODAP} provides pixel-aligned RGB-Event data under challenging conditions, including low illumination and overexposure. 
% Nevertheless, existing datasets rarely combine real paired RGB-Event sensing, a fixed roadside highway viewpoint, diverse daytime and nighttime operating conditions, and a dedicated evaluation protocol for unseen unlit nighttime scenes. EVHW is designed to address this combination of requirements.
Table~\ref{tab:dataset-comparison} compares EVHW with representative event-based traffic datasets. Nevertheless, existing datasets offer limited coverage of real-world roadside highway perception, particularly in unlit nighttime environments where poorly illuminated vehicle bodies, intense headlight glare, and high-speed motion jointly challenge visual sensing. EVHW fills this gap with paired RGB-Event recordings spanning dense and sparse traffic across daytime, dusk, and nighttime conditions with and without road lighting, providing complete event streams, synchronized RGB frames, vehicle bounding boxes, and track IDs to support systematic evaluation of single-modal and multimodal perception across these conditions.

\subsection{Event-based Detection and RGB-Event Fusion}

Event-based object detection has evolved from recurrent architectures to sparse and Transformer-based models. RED~\cite{Perot2020LearningTD} employs recurrent processing to aggregate asynchronous events and maintain temporal information for object detection. Asynchronous sparse convolutional networks reduce unnecessary computation by updating only activated spatial locations. RVT~\cite{gehrig2023recurrent} introduces recurrent vision Transformers to model both spatial and temporal dependencies, while SAST~\cite{peng2024scene} further improves efficiency through sparsity-aware attention. Recent approaches such as LEOD~\cite{Wu2023LEODLO} exploit temporal consistency and unlabeled event streams to improve data efficiency. EvRT-DETR~\cite{Torbunov2024EvRTDETRLS} instead adapts pretrained image detectors to event representations, showing that knowledge from mature frame-based detectors can also benefit event-based perception. RGB-Event fusion~\cite{tomy2022fusing} aims to combine the rich texture and semantic information of RGB images with the high temporal resolution and dynamic range of event cameras. Early approaches mainly adopt feature-level fusion, whereas RENet~\cite{zhou2023rgb} introduces recurrent cross-modal interaction to aggregate complementary temporal information. SODFormer~\cite{Li2023SODFormerSO} employs asynchronous attention to fuse frames and events with different sampling frequencies. More recent methods increasingly focus on the practical limitations of multimodal sensing. DAGr~\cite{gehrig2024low} uses asynchronous graph representations for low-latency perception, and ACGR~\cite{Li2025AsynchronousCG} models cross-modal information through an asynchronous collaborative graph.
More recently, FAOD~\cite{zhang2024faod} addresses the temporal and spatial mismatch between low-frequency RGB frames and high-frequency events through frequency-adaptive alignment, while MCFNet~\cite{liu2025mcfnet} combines optical-flow-based event correction with Mamba-based adaptive cross-modal fusion for robust detection under challenging traffic conditions.

\begin{table*}[t]
\centering
\footnotesize
\setlength{\tabcolsep}{3pt}
\renewcommand{\arraystretch}{1.08}
\caption{EVHW dataset statistics by site and lighting condition.
Sequence counts are reported for each split.
Frames, boxes, and tracks are averaged over recording sessions.
Boxes per labeled frame and class percentages are computed from pooled
counts within each site and condition.
Night-Lit and Night-Dark denote nighttime scenes with and without street
lighting, respectively.}
\begin{tabular*}{\textwidth}{@{\extracolsep{\fill}}ll*{11}{r}@{}}
\toprule
\multirow{2}{*}{\textbf{Site}} &
\multirow{2}{*}{\textbf{Condition}} &
\multirow{2}{*}{\textbf{Sess.}} &
\multicolumn{4}{c}{\textbf{Sequences}} &
\multicolumn{3}{c}{\textbf{Per-session averages}} &
\multicolumn{3}{c}{\textbf{Annotation statistics}} \\
\cmidrule(lr){4-7}
\cmidrule(lr){8-10}
\cmidrule(l){11-13}
& & &
Train & Val & Test & Total &
Frames & Boxes & Tracks &
B/F & Car (\%) & Truck (\%) \\
\midrule
\multirow{3}{*}{Longda}
& Daytime
& 6  & 23 & 6  & 5 & 34
& 1,679 & 7,204 & 125.0 & 4.29 & 72.1 & 27.9 \\
& Dusk
& 7  & 29 & 12 & 7 & 48
& 1,962 & 8,811 & 154.4 & 4.49 & 70.5 & 29.5 \\
& Night-Lit
& 16 & 59 & 15 & 9 & 83
& 1,442 & 8,098 & 98.1  & 5.61 & 71.0 & 29.0 \\
% \addlinespace[2pt]
\multirow{2}{*}{Shaohui}
& Daytime
& 2  & 5  & 3  & 1 & 9
& 682 & 980 & 12.0 & 1.44 & 96.5 & 3.5 \\
& Night-Dark
& 21 & 92 & 23 & 8 & 123
& 792 & 992 & 12.2 & 1.25 & 87.2 & 12.8 \\
\midrule
\multicolumn{2}{@{}l}{\textbf{Dataset total}} &
\textbf{52} & \textbf{208} & \textbf{59} & \textbf{30} &
\textbf{297} & \multicolumn{6}{c@{}}{} \\
\bottomrule
\end{tabular*}

\label{tab:dataset_statistics}
\end{table*}

\section{EVHW Dataset}

\begin{figure*}[t]
    \centering

    \begin{minipage}[b]{0.28\textwidth}
        \centering
        \includegraphics[width=\linewidth]{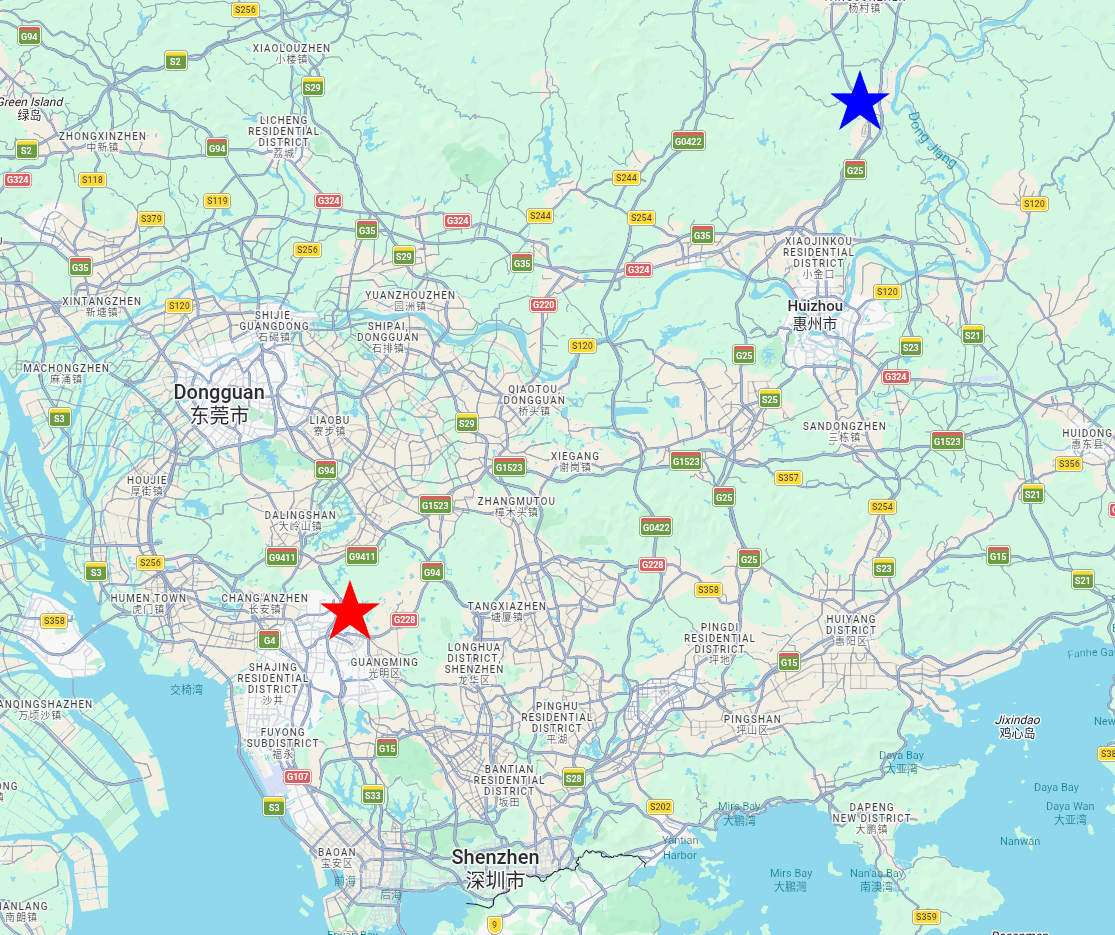}
        % \par\vspace{2pt}
        {\small\textbf{(a)}}
    \end{minipage}%
    \hfill
    \begin{minipage}[b]{0.33\textwidth}
        \centering
        \includegraphics[width=\linewidth]{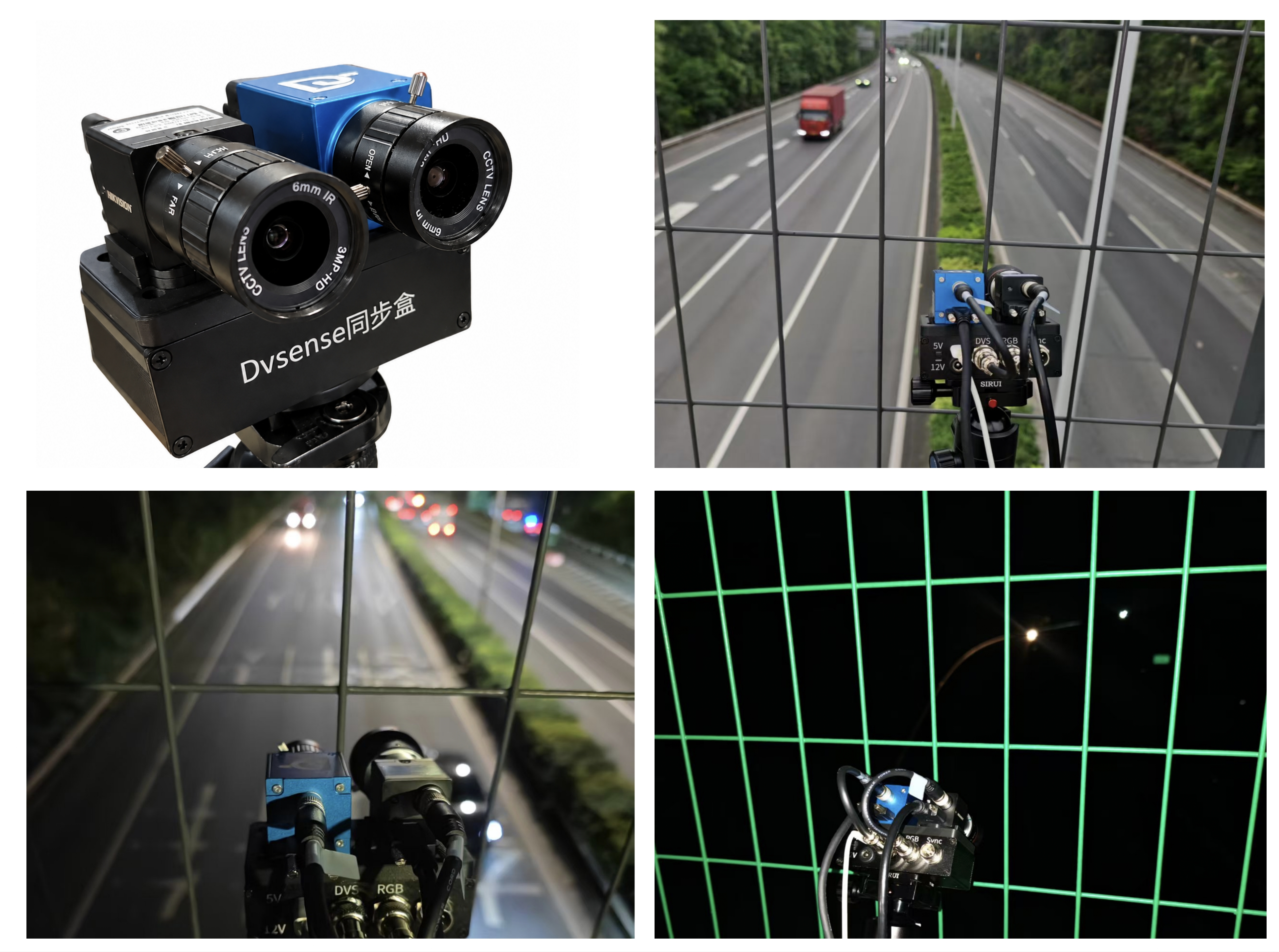}
        % \par\vspace{2pt}
        {\small\textbf{(b)}}
    \end{minipage}%
    \hfill
    \begin{minipage}[b]{0.38\textwidth}
        \centering
        \includegraphics[width=\linewidth]{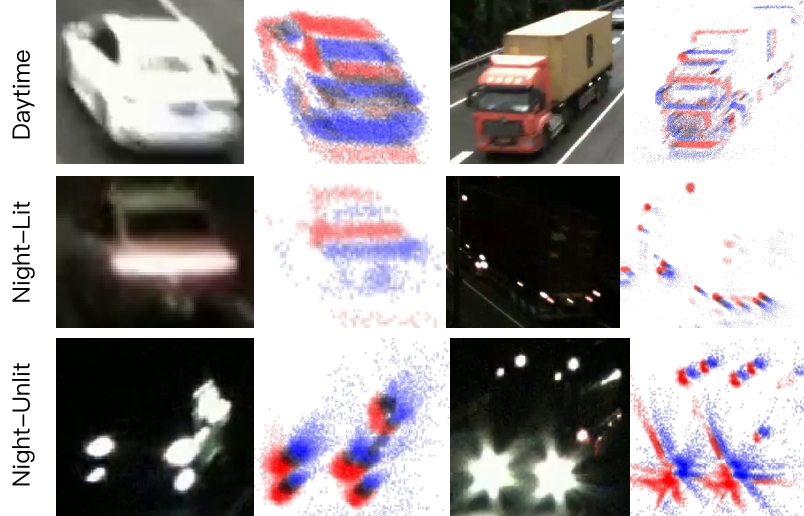}
        % \par\vspace{2pt}
        {\small\textbf{(c)}}
    \end{minipage}
    \vspace{0mm}
    \caption{
        (a) Geographic locations of the data collection sites.
        The red star marks the Longda Highway site, and the blue star
        marks the Shaohui Highway site.
        (b) Overview of the data acquisition setup and collection sites.
        The top-left panel shows the sensor rig. The top-right and
        bottom-left panels show Longda during daytime and lit nighttime,
        respectively. The bottom-right panel shows Shaohui during unlit
        nighttime.
        (c) Paired RGB and event examples under daytime, lit nighttime,
        and unlit nighttime conditions.
    }
    \label{fig:evhw_statistics}
\end{figure*}

\subsection{Dataset Overview}
EVHW is a real-world RGB-Event multimodal dataset designed for fixed-view roadside highway vehicle perception, aiming to support all-day vehicle detection and research on cross-scene robustness under nighttime low-light conditions. The dataset covers typical highway operating conditions, including daytime, illumination transition, nighttime with road lighting, and nighttime with no illumination, and organizes the data using a hierarchical structure of site, session, sequence, and frame/event stream. Within each session, individual sequences are segmented from longer continuous recordings into non-overlapping clips separated by temporal gaps, ensuring that no vehicles span across adjacent sequence boundaries. 
% A session is a higher-level organizational unit that groups sequences collected under the same camera setup and operating condition, whereas a sequence is the complete temporally continuous recording unit used for dataset partitioning. 
Detailed statistics are provided in Table~\ref{tab:dataset_statistics}.
The dataset uses vehicle detection as its primary benchmark task, with the current annotation categories including car and truck, while vehicle tracking IDs are retained in the annotation files to support future research on multi-object tracking. This design enables EVHW to focus on highway vehicle perception and deployment robustness rather than fine-grained vehicle type recognition. Figure~\ref{fig:overview} summarizes the composition of EVHW, including the distribution of frames and sequences across five highway operating conditions, the proportions of car and truck annotations, and the distribution of vehicle bounding-box sizes.

\subsection{Data Acquisition and Sensor setup}
The EVHW data were collected on the Longda Highway in Shenzhen, China, and the Shaohui Highway in Huizhou, China; the specific locations are shown in Fig.~\ref{fig:evhw_statistics} (a). The two collection sites exhibit clear differences in road structure, traffic density, background appearance, and lighting infrastructure. Specifically, the Longda Highway is an urban arterial expressway with highly dense traffic, whereas the Shaohui Highway is located in a remote mountainous area with very sparse traffic. Accordingly, based on the collection site, traffic density, illumination conditions, and road-lighting status, the dataset is organized into five representative highway operating scenarios: Heavy-Daytime, Heavy-Dusk, Heavy-Nighttime-Lit, Sparse-Daytime, and Sparse-Nighttime-Dark. Among them, Heavy-Daytime corresponds to daytime conditions with high traffic density; Heavy-Dusk describes the illumination transition process from daytime to nighttime; Heavy-Nighttime-Lit covers high-density nighttime scenes characterized by road lighting, vehicle headlights, glare, and road reflections; Sparse-Daytime primarily contains sparse traffic; and Sparse-Nighttime-Dark simultaneously features sparse traffic, the absence of road lighting, and low RGB visibility. 
These scenarios capture joint variations in lighting, traffic density, and site characteristics, reflecting different real-world highway operating conditions. Representative on-site scene examples for each scenario are illustrated in Fig.~\ref{fig:evhw_statistics} (c). 

The data acquisition system consists of a DVSense DVSLume Event camera~\cite{dvsense_dvslume}, a Hikrobot industrial RGB camera, and a DvsBox-Sync synchronization box, as illustrated in the upper-left corner of Fig.~\ref{fig:evhw_statistics}(b). The DvsBox-Sync provides hardware-level temporal synchronization between the RGB and event cameras. 
The two cameras are mounted side by side on the same plane with a compact physical baseline and approximately parallel optical axes, ensuring substantial field-of-view overlap. Spatial correspondence is established via an offline planar homography estimated from manually selected cross-modal landmarks, warping event representations into the RGB coordinate system prior to annotation and multimodal training. Because roadside highway cameras observe traffic from elevated, long-range viewpoints over a largely planar road surface, this planar transformation achieves tight spatial alignment across lanes.
The dataset release will include the intrinsics and distortion coefficients of both cameras, the inter-camera extrinsics, and the homographies. Detailed sensor specifications are provided in Table~\ref{tab:sensor_specifications}. Furthermore, compared with coaxial setups that rely on beam splitters—which attenuate incoming light by half and severely degrade low-light sensitivity—this compact side-by-side configuration preserves full optical throughput for unlit nighttime sensing, lowers hardware costs, and enables seamless integration into existing roadside ITS infrastructure.

\begin{table}[htbp]
    \centering
    \small
    \setlength{\tabcolsep}{6pt}
    \renewcommand{\arraystretch}{1.12}
    \caption{Camera specifications and hardware synchronization for EVHW data acquisition.}
    \begin{tabularx}{\columnwidth}{@{}p{0.36\columnwidth}X@{}}
        \toprule
        \textbf{Sensor Type} & \textbf{Description} \\
        \midrule

        DVSense DVSLume
        &
        DVS event camera \newline
        Sony IMX636 event-based vision sensor \newline
        $1280 \times 720$ pixels \newline
        $4.8\,\mu\mathrm{m}$ pixel size \newline
        $>110\,\mathrm{dB}$ dynamic range 
        % Event format: $(x,y,t,p)$
        \\

        \midrule

        Hikrobot MV-CU013-A0UC
        &
        RGB industrial camera \newline
        $1280 \times 1024$ pixels \newline
        $4.8\,\mu\mathrm{m}$ pixel size \newline
        30\,Hz acquisition frame rate
        \\

        \midrule

        DvsBox-Sync
        &
        Parallel dual-camera mounting with a fixed baseline \newline
        % Overlapping fields of view and approximately parallel optical axes \newline
        RGB Trigger Out to DVS Trigger In synchronization \newline
        Microsecond-level temporal alignment 
        % Replaceable RGB and DVS camera modules \newline
        % Type-C or network-camera interface support \newline
        % 5\,V Type-C or 12\,V DC5521 power input \newline
        % Dimensions: $95 \times 53.3 \times 30.2\,\mathrm{mm}$
        \\

        \bottomrule
    \end{tabularx}
    \vspace{0mm}
    
        \label{tab:sensor_specifications}
\end{table}

\subsection{Data Preprocessing and Annotation}

EVHW provides the complete event stream for each sequence, and the raw event stream is not converted into a fixed event representation in the released dataset, allowing users to construct representations with different temporal resolutions and aggregation strategies according to their models.
Each event is represented as
$e_i = (x_i, y_i, t_i, p_i)$, where $(x_i,y_i)$ denotes the pixel location, $t_i$ is the event timestamp, and $p_i \in \{-1,+1\}$ denotes the event polarity.
% During data preprocessing, EVHW first establishes temporal correspondences between cross-modal samples based on the timestamps of the RGB images and the event stream. For each RGB image timestamp, a fixed-length temporal window is extracted from the continuous raw event stream. The events occurring within the exposure time window of each image are projected onto the two-dimensional pixel plane to construct a polarity binary event image, in which positive- and negative-polarity events are encoded using different colors. This representation records only whether an event of the corresponding polarity occurs at each pixel location and does not accumulate the number of events.
To suppress isolated background noise events, a Background Activity Filter (BAF) based on local spatiotemporal correlation is applied to preprocess the raw event stream. Only events for which a preceding event occurs within a ($3 \times 3$) neighborhood and within a temporal interval of no more than ($2000,\mu\mathrm{s}$) are retained \cite{liu2015baf}. Example visualizations of EVHW samples along with their corresponding annotations are shown in Fig.~\ref{fig:rgb_event_samples}. EVHW provides the raw asynchronous event stream for each sequence.

% Vehicle annotations in EVHW are produced using the CVAT annotation tool~\cite{sekachev_cvat}, with the RGB images overlaid with the corresponding polarity binary event image as the annotation reference. The annotations contain two vehicle categories: car and truck. Bounding boxes are annotated according to the actual visible extent of each vehicle in the overlaid image. In nighttime dark scenes, vehicles that are primarily visible through headlights, contours, or road reflections are included in the annotations only when their spatial extent can be reasonably determined.
% EVHW is divided into training, validation, and test sets at an approximate ratio of 7:2:1. 
% The split is performed at the sequence level rather than the frame level. All temporally continuous RGB frames and events belonging to the same sequence are assigned exclusively to one subset, preventing temporally adjacent samples from being distributed across the training, validation, and test sets.
% Because different sequences collected within the same session may share a fixed camera viewpoint and background,The numbers of sessions, sequences, and acquisition durations are reported in table~\ref{tab:dataset_sequences}.

Vehicle annotations in EVHW are performed entirely manually using the CVAT annotation tool~\cite{sekachev_cvat} without automated model assistance. The label set includes two foreground categories, car and truck. We provide both joint overlay annotations, referenced against aligned RGB and binary event streams, and independent single-modality annotations labeled directly on native RGB frames and event representations. Bounding boxes are manually annotated to match the visible physical extent of each vehicle. In unlit nighttime scenes where vehicle bodies are submerged in darkness, targets visible primarily through headlights, silhouette contours, or road reflections are annotated only when their spatial boundaries can be reasonably determined.
Following this manual annotation protocol, EVHW is partitioned into training, validation, and test subsets at an approximate sequence ratio of 7:2:1. The split is performed strictly at the sequence level rather than the frame level. All temporally continuous RGB frames and asynchronous event streams from a given sequence are assigned exclusively to a single split, preventing temporal information leakage across subsets. 
% Table~\ref{tab:dataset_statistics} provides the detailed sequence counts, session numbers, and acquisition durations across different highway operating scenarios.

\section{Benchmark Protocol}

\begin{table*}[htbp]
\centering
\scriptsize
\setlength{\tabcolsep}{2pt}
\renewcommand{\arraystretch}{1.1}
\caption{
Detection performance across five highway operating scenarios
and the overall test set.
Bold indicates the best result in each column.
}
\resizebox{\textwidth}{!}{%
\begin{tabular}{lll*{6}{cc}}
\toprule
\textbf{Method}
& \textbf{Modality}
& \textbf{Backbone/Size}
& \multicolumn{2}{c}{\shortstack{\textbf{Heavy}\\\textbf{Daytime}}}
& \multicolumn{2}{c}{\shortstack{\textbf{Heavy}\\\textbf{Dusk}}}
& \multicolumn{2}{c}{\shortstack{\textbf{Heavy}\\\textbf{Night-Lit}}}
& \multicolumn{2}{c}{\shortstack{\textbf{Sparse}\\\textbf{Daytime}}}
& \multicolumn{2}{c}{\shortstack{\textbf{Sparse}\\\textbf{Night-Dark}}}
& \multicolumn{2}{c}{\textbf{Overall}} \\
\cmidrule(lr){4-5}
\cmidrule(lr){6-7}
\cmidrule(lr){8-9}
\cmidrule(lr){10-11}
\cmidrule(lr){12-13}
\cmidrule(lr){14-15}
& &
& AP $\uparrow$ & AP50 $\uparrow$
& AP $\uparrow$ & AP50 $\uparrow$
& AP $\uparrow$ & AP50 $\uparrow$
& AP $\uparrow$ & AP50 $\uparrow$
& AP $\uparrow$ & AP50 $\uparrow$
& AP $\uparrow$ & AP50 $\uparrow$ \\
\midrule

YOLOv11~\cite{khanam2024yolov11}
& RGB & Medium
& 0.784 & 0.987
& 0.776 & 0.963
& 0.695 & 0.956
& 0.323 & 0.478
& 0.581 & 0.978
& 0.729 & 0.963 \\

YOLOv11~\cite{khanam2024yolov11}
& RGB & Large
& \textbf{0.786} & \textbf{0.989}
& 0.772 & 0.963
& 0.698 & 0.946
& 0.460 & 0.636
& 0.523 & 0.917
& 0.731 & 0.960 \\

YOLOv26~\cite{sapkota2025yolo26}
& RGB & Medium
& 0.773 & 0.981
& 0.778 & 0.960
& 0.708 & 0.952
& 0.253 & 0.356
& 0.548 & 0.974
& 0.734 & 0.958 \\

RT-DETR~\cite{zhao2024detrs}
& RGB & Large
& 0.773 & 0.981
& 0.778 & 0.963
& 0.711 & 0.958
& 0.368 & 0.502
& 0.542 & 0.967
& 0.735 & 0.962 \\

\midrule

RVT~\cite{gehrig2023recurrent}
& Event & Small
& 0.716 & 0.988
& \textbf{0.838} & 0.990
& 0.804 & \textbf{0.990}
& 0.861 & \textbf{0.995}
& 0.552 & 0.986
& \textbf{0.789} & 0.989 \\

RVT~\cite{gehrig2023recurrent}
& Event & Base
& 0.710 & 0.987
& 0.826 & \textbf{0.991}
& \textbf{0.816} & \textbf{0.990}
& \textbf{0.889} & \textbf{0.995}
& 0.538 & \textbf{0.994}
& 0.788 & \textbf{0.990} \\

SAST~\cite{peng2024scene}
& Event & Base
& 0.706 & 0.982
& 0.671 & 0.952
& 0.691 & 0.924
& 0.607 & 0.886
& 0.565 & 0.987
& 0.684 & 0.949 \\

EVRT-DETR~\cite{Torbunov2024EvRTDETRLS}
& Event & PResNet-18
& 0.690 & 0.976
& 0.701 & 0.952
& 0.699 & 0.914
& 0.678 & 0.850
& 0.567 & 0.983
& 0.695 & 0.943 \\

\midrule

RGB-EVS-FPN~\cite{tomy2022fusing}
& RGB+Event & ResNet-50
& 0.763 & 0.978
& 0.691 & 0.917
& 0.539 & 0.708
& 0.615 & 0.798
& 0.503 & 0.848
& 0.627 & 0.833 \\

RENet~\cite{zhou2023rgb}
& RGB+Event & ResNet-101+ResNet-18
& 0.662 & 0.969
& 0.577 & 0.927
& 0.432 & 0.738
& 0.486 & 0.908
& 0.543 & 0.972
& 0.525 & 0.856 \\

SODFormer~\cite{Li2023SODFormerSO}
& RGB+Event & ResNet-50
& 0.429 & 0.871
& 0.398 & 0.859
& 0.236 & 0.588
& 0.497 & 0.939
& 0.445 & 0.941
& 0.330 & 0.739 \\

DAGR~\cite{gehrig2024low}
& RGB+Event & ResNet-50
& 0.672 & 0.937
& 0.624 & 0.911
& 0.573 & 0.837
& 0.641 & 0.972
& 0.506 & 0.952
& 0.606 & 0.886 \\

FAOD~\cite{zhang2024faod}
& RGB+Event & Base
& 0.745 & 0.964
& 0.795 & 0.963
& 0.758 & 0.928
& 0.648 & 0.793
& \textbf{0.653} & 0.987
& 0.761 & 0.946 \\

\bottomrule
\end{tabular}%
}
\vspace{0mm}

\label{tab:results}
\end{table*}

\subsection{Task}
EVHW defines vehicle detection as the primary benchmark task. Given an input observation at timestamp $t$, a detector predicts bounding boxes, optional class labels, and confidence scores:
\begin{equation}
\mathcal{Y}_t = \{(b_i, c_i, s_i)\}_{i=1}^{N_t},
\end{equation}
where $b_i$ is a bounding box, $c_i$ is an optional class label, and $s_i$ is the confidence score. The benchmark supports RGB-only, Event-only, and RGB-Event fusion models. 

To thoroughly evaluate perception models under varying operational challenges, we formulate two complementary evaluation settings based on the sequence-level splits. First, the multi-scenario evaluation utilizes the complete dataset split across all five operating conditions to benchmark overall and scenario-specific performance. Second, the cross-site generalization setting evaluates out-of-domain transferability. In this setting, models are trained and selected exclusively on sequences from the Longda Highway source domain and evaluated directly on held-out unlit nighttime sequences from the Shaohui Highway target domain, testing model resilience against unseen environment shifts without target-domain adaptation.

\subsection{Metrics}

EVHW adopt standard COCO-style Average Precision (AP) averaged over IoU thresholds from 0.50 to 0.95 as the primary evaluation metric and additionally report $AP_{50}$ at an IoU threshold of 0.50 to assess coarse localization reliability. Across all benchmark evaluations, ground-truth targets are defined using the joint overlay annotations to ensure a strictly unified and fair spatial reference for comparing RGB-only, Event-only, and cross-modal fusion methods.
For cross-site evaluation, we report AP and AP$_{50}$ on the Shaohui Night-Dark test sequences using models trained and selected exclusively on Longda data. For descriptive reference, we additionally report the differences between the overall results in Table~\ref{tab:results} and the corresponding cross-site results.

% To examine spatial sensitivity across lighting conditions, we report scale-specific metrics ($AP_S$, $AP_M$, and $AP_L$) following standard COCO scale definitions. For the cross-site generalization setting, we evaluate the AP difference $\Delta AP = AP_{src} - AP_{tgt}$ quantify performance degradation under environmental shifts.

\begin{table}[htbp]
\centering
\scriptsize
\setlength{\tabcolsep}{3pt}
\renewcommand{\arraystretch}{1.1}
\caption{
Scale-specific detection AP under nighttime conditions.
}
\resizebox{\columnwidth}{!}{%
\begin{tabular}{lrrrrrr}
\toprule
\textbf{Method}
& \multicolumn{3}{c}{\textbf{Night-Lit}}
& \multicolumn{3}{c}{\textbf{Night-Dark}} \\
\cmidrule(lr){2-4}
\cmidrule(lr){5-7}
& AP$_S$ & AP$_M$ & AP$_L$
& AP$_S$ & AP$_M$ & AP$_L$ \\
\midrule
YOLOv11-M~\cite{khanam2024yolov11}
& 0.336 & 0.681 & 0.741
& 0.529 & 0.633 & 0.490 \\
YOLOv11-L~\cite{khanam2024yolov11}
& 0.295 & 0.688 & 0.734
& 0.467 & 0.599 & 0.447 \\
YOLOv26-M~\cite{sapkota2025yolo26}
& 0.310 & 0.689 & 0.746
& 0.507 & 0.608 & 0.455 \\
RT-DETR-L~\cite{zhao2024detrs}
& 0.303 & 0.701 & 0.746
& 0.439 & 0.617 & 0.462 \\
\midrule
RVT-Small~\cite{gehrig2023recurrent}
& 0.442 & 0.784 & 0.857
& \textbf{0.648} & 0.566 & 0.451 \\
RVT-Base~\cite{gehrig2023recurrent}
& \textbf{0.473} & \textbf{0.795} & \textbf{0.864}
& 0.563 & 0.533 & 0.492 \\
SAST-Base~\cite{peng2024scene}
& 0.289 & 0.648 & 0.794
& 0.579 & 0.572 & 0.487 \\
EVRT-DETR~\cite{Torbunov2024EvRTDETRLS}
& 0.257 & 0.658 & 0.804
& 0.588 & 0.606 & 0.478 \\
\midrule
RGB-EVS-FPN~\cite{tomy2022fusing}
& 0.191 & 0.509 & 0.772
& 0.223 & 0.537 & 0.542 \\
RENet~\cite{zhou2023rgb}
& 0.092 & 0.357 & 0.623
& 0.382 & 0.518 & 0.570 \\
SODFormer~\cite{Li2023SODFormerSO}
& 0.201 & 0.157 & 0.533
& 0.345 & 0.477 & 0.428 \\
DAGR~\cite{gehrig2024low}
& 0.122 & 0.546 & 0.724
& 0.377 & 0.525 & 0.469 \\
FAOD-Base~\cite{zhang2024faod}
& 0.429 & 0.738 & 0.807
& 0.551 & \textbf{0.660} & \textbf{0.596} \\
\bottomrule
\end{tabular}%
}

\label{tab:night_scale_ap}
\end{table}

\begin{table}[htbp]
\centering
\scriptsize
\setlength{\tabcolsep}{3pt}
\renewcommand{\arraystretch}{1.1}

\caption{Cross-site detection results for models trained and selected
exclusively on Longda and evaluated on Shaohui Night-Dark.}
\begin{tabular*}{\columnwidth}{@{\extracolsep{\fill}}lcccc@{}}
\toprule
\textbf{Method}
& \multicolumn{2}{c}{\textbf{Cross-Site Test}}
& \multicolumn{2}{c}{\textbf{Ref Difference}} \\
\cmidrule(lr){2-3}
\cmidrule(lr){4-5}
& AP $\uparrow$ & AP$_{50}$ $\uparrow$
& $\Delta$AP  & $\Delta$AP$_{50}$  \\
\midrule

YOLOv11-M~\cite{khanam2024yolov11}
& 0.204 & 0.535 & 0.525 & 0.428 \\

YOLOv11-L~\cite{khanam2024yolov11}
& 0.181 & 0.467 & 0.550 & 0.493 \\

YOLOv26-M~\cite{sapkota2025yolo26}
& 0.215 & 0.519 & 0.519 & 0.439 \\

RT-DETR-L~\cite{zhao2024detrs}
& 0.207 & 0.485 & 0.528 & 0.477 \\

\midrule

RVT-Small~\cite{gehrig2023recurrent}
& 0.493 & 0.764 & 0.296 & 0.225 \\

RVT-Base~\cite{gehrig2023recurrent}
& 0.499 & 0.775 & 0.289 & 0.215 \\

SAST-Base~\cite{peng2024scene}
& \textbf{0.508} & \textbf{0.783} & 0.176 & 0.166 \\

\midrule

RGB-EVS-FPN~\cite{tomy2022fusing}
& 0.130 & 0.338 & 0.497 & 0.495 \\

RENet~\cite{zhou2023rgb}
& 0.181 & 0.398 & 0.344 & 0.458 \\

SODFormer~\cite{Li2023SODFormerSO}
& 0.173 & 0.374 & 0.157 & 0.365 \\

FAOD-Base~\cite{zhang2024faod}
& 0.176 & 0.403 & 0.585 & 0.543 \\

\bottomrule
\end{tabular*}

\label{tab:ndt_results}
\end{table}

\section{Dataset Evaluation}
\subsection{Baseline Methods and Settings}

We evaluate 13 detector configurations across three modality settings. For all event-based and fusion baselines, we strictly follow the event representations and temporal aggregation windows specified in their original implementations. All models are optimized solely using the designated training splits, and model checkpoints are selected based on validation set performance. The test sets are strictly reserved for final evaluation without hyperparameter tuning.

% The comparison of the detection performance of different perception modalities on EVHW is conducted by establishing three categories of baselines: RGB-only, Event-only, and RGB-Event fusion.
% The RGB-only baselines include YOLO11 Medium, YOLO11 Large, YOLO26 Medium, and RT-DETR Large.
% The Event-only baselines include RVT Small, RVT Base, and SAST Base. The RGB-Event fusion baselines include RGB-EVS-FPN, RENet, and SODFormer.
% These methods represent typical technical paradigms for conventional frame-based object detection, event-based vision detection, and cross-modal feature fusion, respectively. For each event-based and fusion baseline, we follow the event representation and temporal aggregation strategy specified in its original implementation.
% All models are optimized using only the training set specified by the corresponding protocol, and the final checkpoint is selected according to validation-set performance. The test set is not involved in model selection or hyperparameter tuning. 

% Because the models differ in network architecture, pretraining source, and training paradigm, the baseline results are primarily intended to characterize the performance of existing methods under unified data splits and evaluation metrics. They should not be interpreted as a general ranking of modality superiority in the absence of strict control over the training budget. In particular, for RGB-Event fusion methods, spatial alignment errors and differences in event representations may exert more pronounced effects. 

\subsection{Multi-Scenario Benchmark Results}

Table~\ref{tab:results} summarizes detection performance across five operating scenarios and the complete test set. 
Across the full benchmark, the strongest event-based models outperform frame-based detectors. This advantage originates from the fixed roadside perspective, where the absence of camera ego-motion allows event streams to remain focused around moving traffic participants without being corrupted by background event noise.
A scenario-specific breakdown highlights distinct behavioral differences across illumination conditions. In daytime scenes with dense traffic, RGB models achieve reliable detection by leveraging rich visual textures and geometric contours. 
When transitioning to nighttime scenes with street lighting, event models yield superior detection accuracy compared with RGB baselines, demonstrating the benefit of high dynamic range sensing under artificial illumination and headlight glare.

Under nighttime conditions without road lighting, detection becomes substantially more challenging for all modalities. In this pitch-dark environment, vehicle bodies submerge into the unlit background while vehicle headlights cause strong local glare. Although both RGB and event detectors experience reduced overall AP, both modalities preserve near-perfect coarse localization accuracy ($AP_{50}$). This divergence indicates that identifying target presence from headlights or sparse event bursts is relatively straightforward, whereas accurately regressing complete bounding boxes around unilluminated chassis remains inherently difficult.

Notably, the evaluated RGB-Event fusion baselines exhibit substantial performance divergence across architectures. While conventional designs degrade when corrupted RGB noise dilutes event cues under extreme lighting, adaptive alignment methods such as FAOD outperform all RGB-only baselines. This wide performance gap indicates that effectively exploiting dual-modality complementarity remains an open challenge, calling for further research into adaptive fusion architectures capable of dynamically balancing modality contributions under extreme illumination shifts. Figure~\ref{fig:qualitative_comparison} shows representative detections from YOLOv11, SAST, and RENet under daytime, lit nighttime, and unlit nighttime conditions.

% 5.3
\subsection{Scale-Specific Analysis}
To further investigate the physical factors underlying nighttime perception, Table~\ref{tab:night_scale_ap} evaluates scale-specific detection accuracy ($AP_S$, $AP_M$, and $AP_L$) across lit and unlit conditions as a focused sub-experiment of Table~\ref{tab:results}. Under illuminated nighttime scenes, both RGB and event models achieve their highest precision on large vehicles while maintaining moderate performance on small targets. This behavior aligns with standard perception patterns, where larger targets provide more abundant spatial textures and structural boundaries for bounding-box regression.

In illuminated scenes, RGB, Event, and fusion models all achieve their highest accuracy on large vehicles due to visible chassis structures. In unlit scenes, detection accuracy exhibits an asymmetric response across modalities and scales. 
For small distant targets, both RGB and event detectors show noticeable improvements. 
One possible explanation is that compact headlight cues facilitate the localization of small targets, while poorly visible vehicle bodies make complete bounding-box regression more difficult for large targets. Differences in site characteristics and traffic composition may also contribute to this pattern.

\subsection{Cross-Site Generalization}

To evaluate model transferability under extreme operational shifts, Table~\ref{tab:ndt_results} reports detection performance under the cross-site generalization setting. In this held-out experiment, models trained exclusively on the urban Longda Highway are evaluated directly on unseen, unlit nighttime sequences from the mountainous Shaohui Highway without target-domain adaptation. 

When transferred to the held-out unlit environment, all RGB detectors experience dramatic performance degradation, retaining only a small fraction of their in-domain accuracy. This drop is driven by the compound domain shift between urban expressways and remote highways, which encompasses the complete disappearance of street lighting, extreme contrast between darkness and vehicle headlights, and unfamiliar background geometry. In contrast, event-only models demonstrate substantially stronger transferability, retaining the vast majority of their detection capability. Because static roadside event sensors capture relative temporal brightness changes rather than static visual appearance, their representations remain largely invariant to background textures and ambient illumination shifts.

\begin{table}[t]
\centering
\small
\setlength{\tabcolsep}{4pt}
\renewcommand{\arraystretch}{1.05}
\caption{Daytime and nighttime event rates and sequence counts by collection site.}
\begin{tabular}{lcccc}
\toprule
\textbf{Scene}
& \multicolumn{2}{c}{\textbf{Daytime}}
& \multicolumn{2}{c}{\textbf{Nighttime}} \\
\cmidrule(lr){2-3}
\cmidrule(lr){4-5}
& \textbf{Seq. No.} & \textbf{MEPS}
& \textbf{Seq. No.} & \textbf{MEPS} \\
\midrule
All & 43 & 2.43 & 206 & 0.75 \\
Longda & 34 & 2.71 & 83 & 1.10 \\
Shaohui & 9 & 0.36 & 123 & 0.36 \\
\bottomrule
\end{tabular}

\label{tab:meps_day_night_comparison}
\end{table}

\begin{figure*}[t]
    \centering

    % 控制列之间的水平间距
    \setlength{\tabcolsep}{0pt}

    % 控制行之间的垂直间距
    \renewcommand{\arraystretch}{1}

   \begin{tabular}{
        @{}
        >{\centering\arraybackslash}m{0.04\textwidth}
        *{4}{>{\centering\arraybackslash}m{0.24\textwidth}}
        @{}
    }

        % Column titles
        &
        \textbf{GT} &
        \textbf{YOLOv11} &
        \textbf{SAST} &
        \textbf{RENet} 
        \\[2pt]

        % Row (GT)
        \textbf{(a)}
        &
        \includegraphics[width=\linewidth]{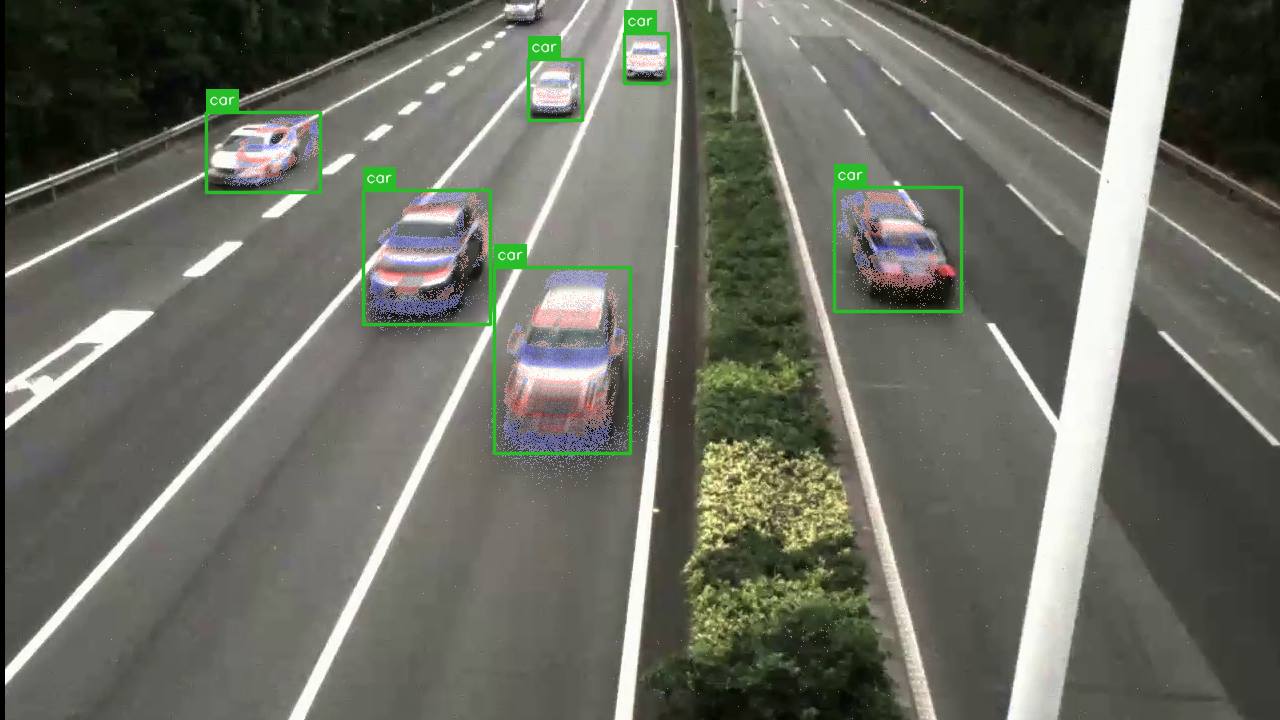}
        &
        \includegraphics[width=\linewidth]{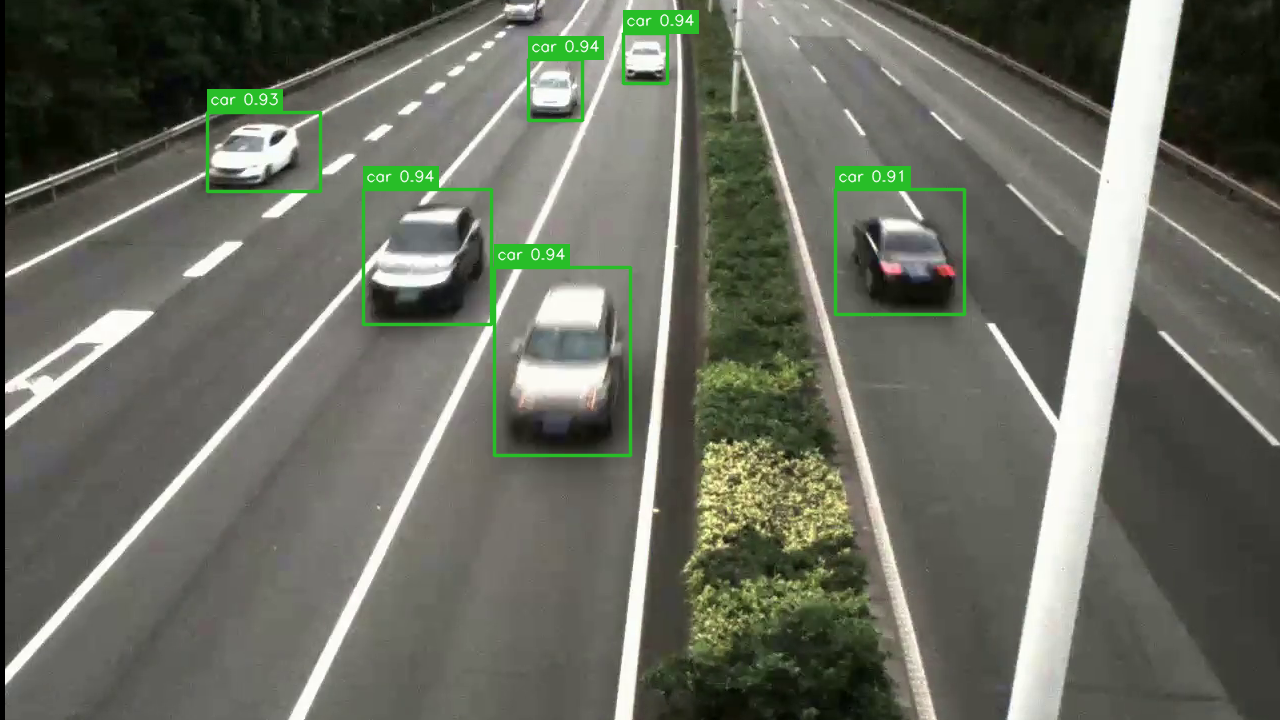}
        &
        \includegraphics[width=\linewidth]{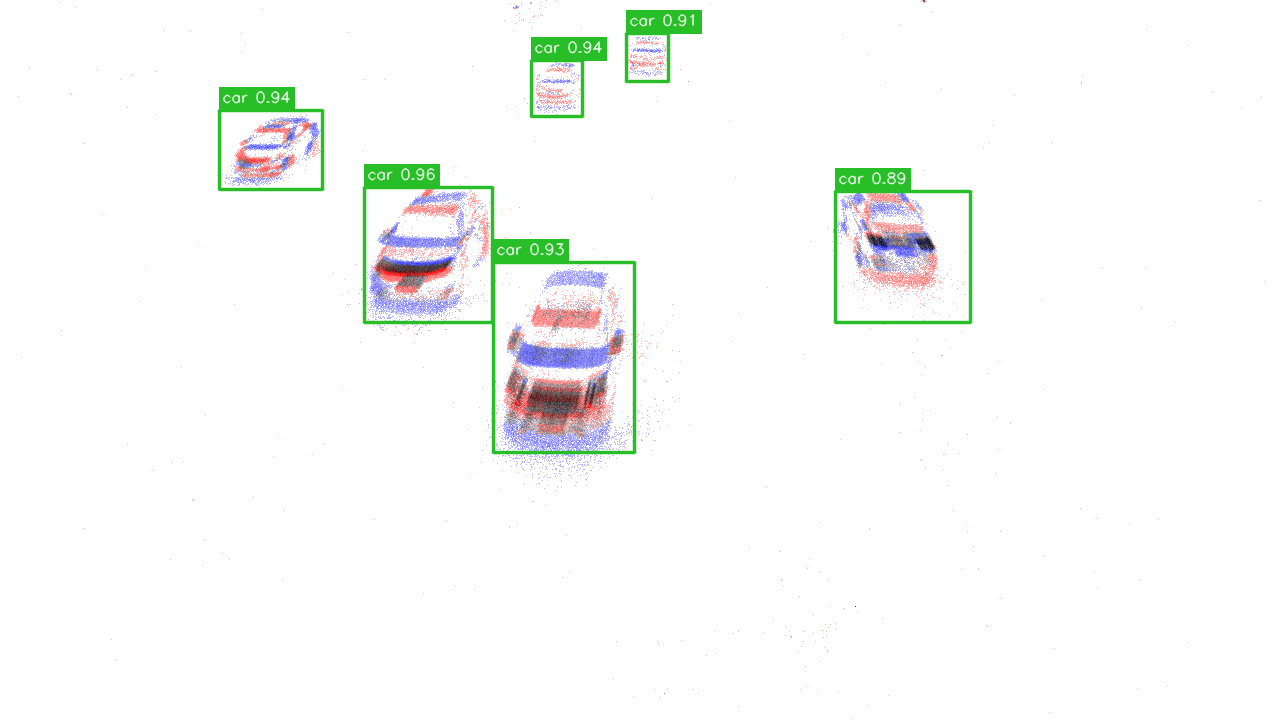}
        &
        \includegraphics[width=\linewidth]{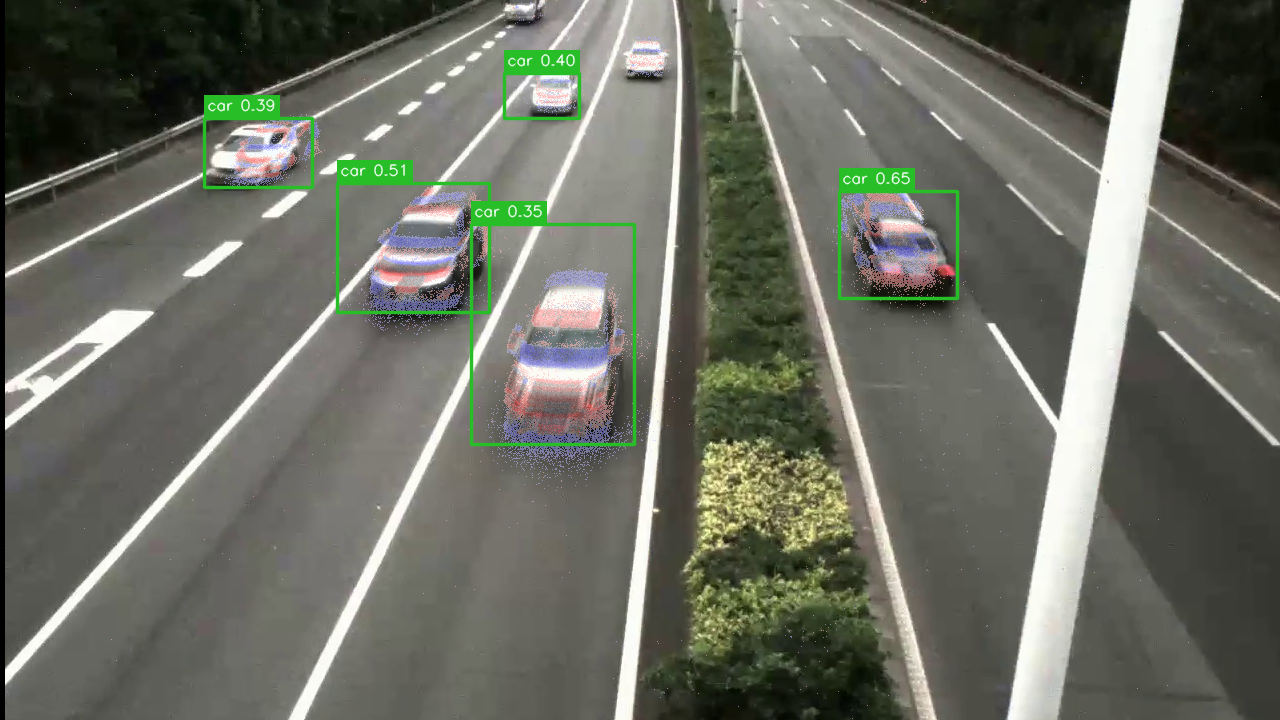}
        \\[-8pt]
        % Row (b)
        \textbf{(b)}
        &
        \includegraphics[width=\linewidth]{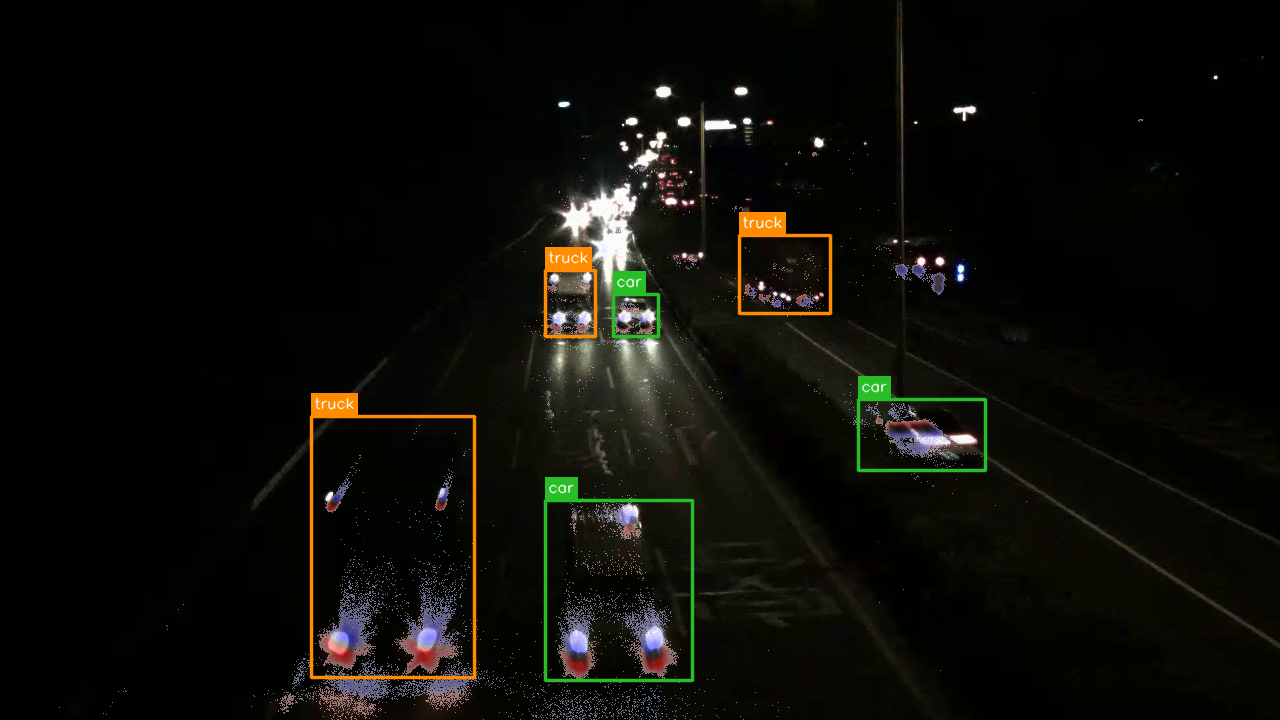}
        &
        \includegraphics[width=\linewidth]{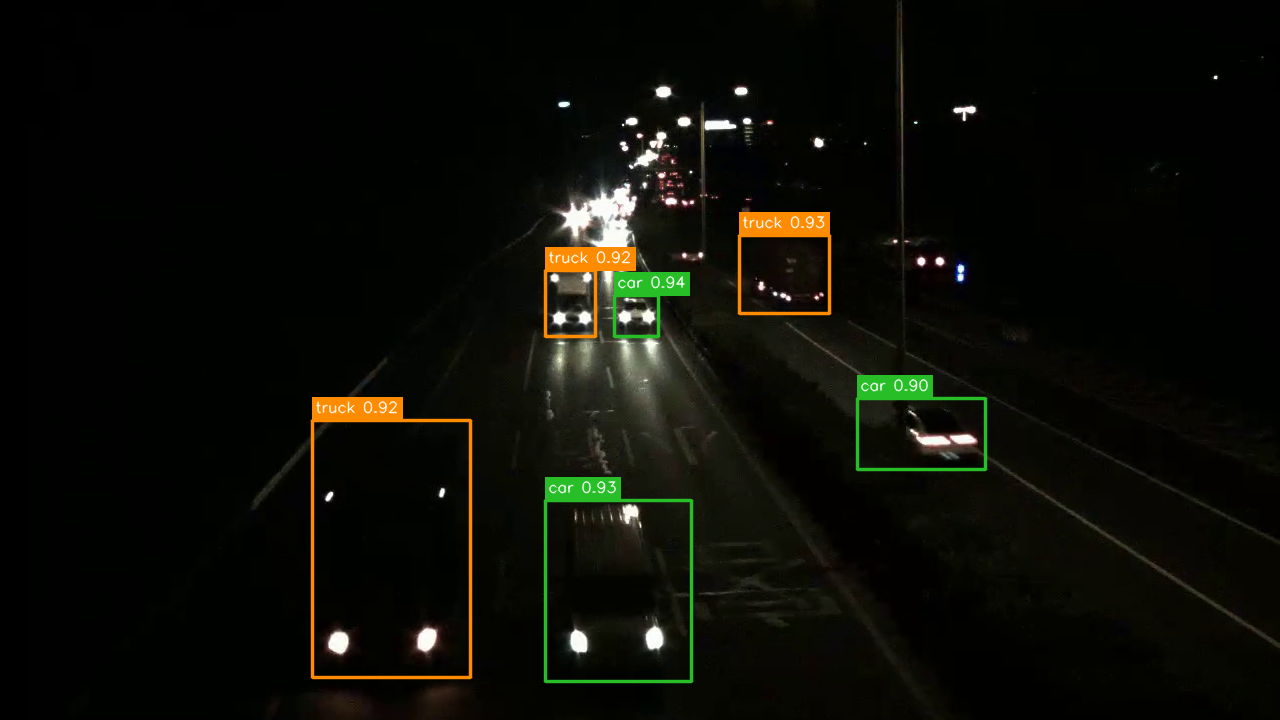}
        &
        \includegraphics[width=\linewidth]{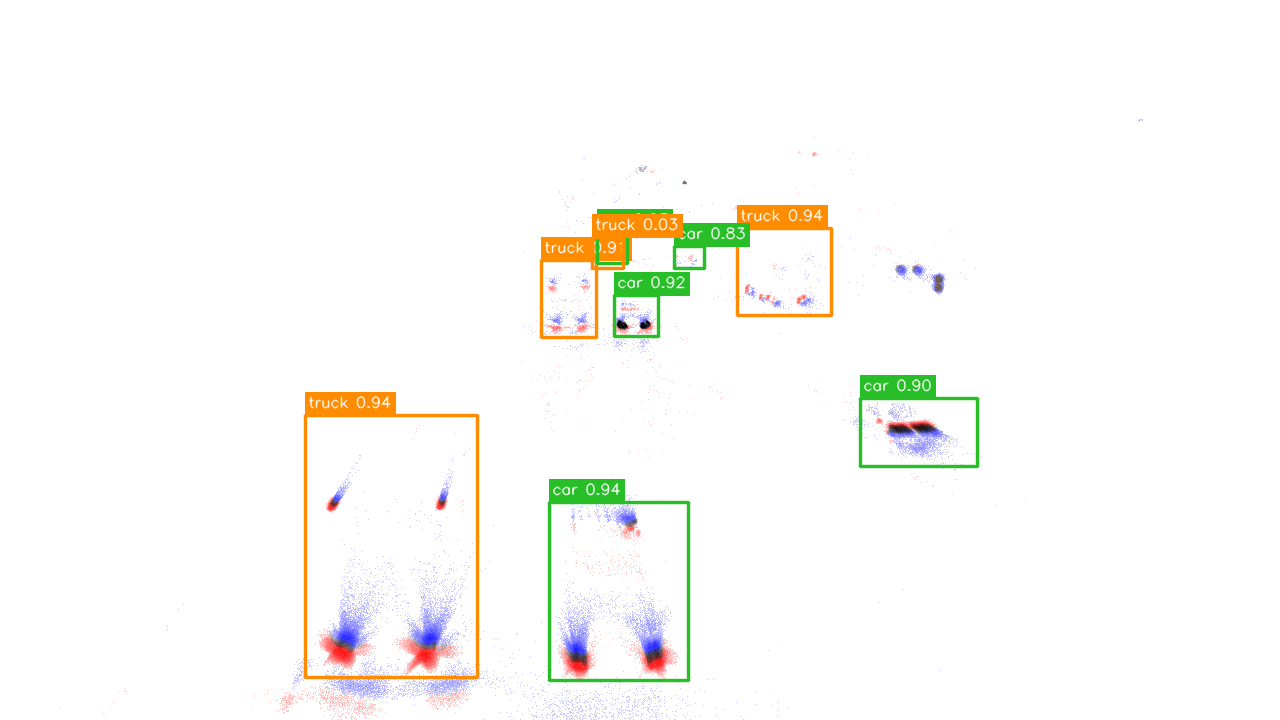}
        &
        \includegraphics[width=\linewidth]{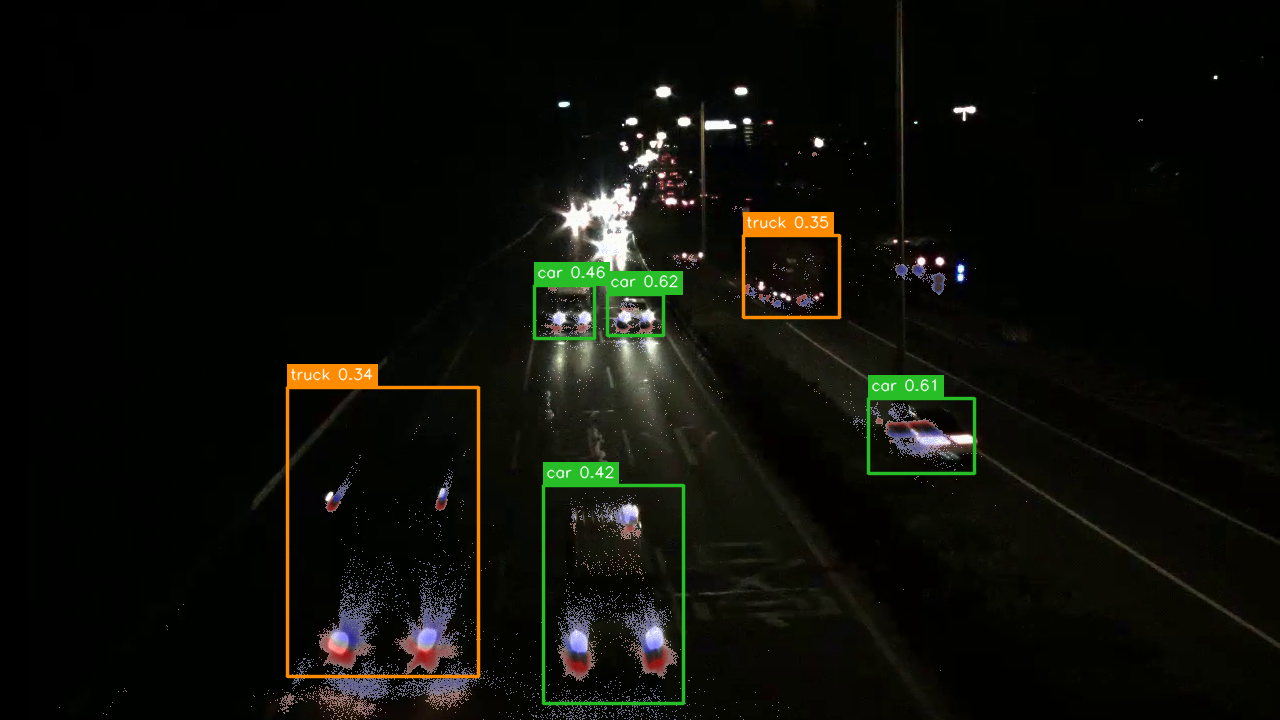}

        \\[-13.7pt]

        % Row (c)
        \textbf{(c)}
        &
        \includegraphics[width=\linewidth]{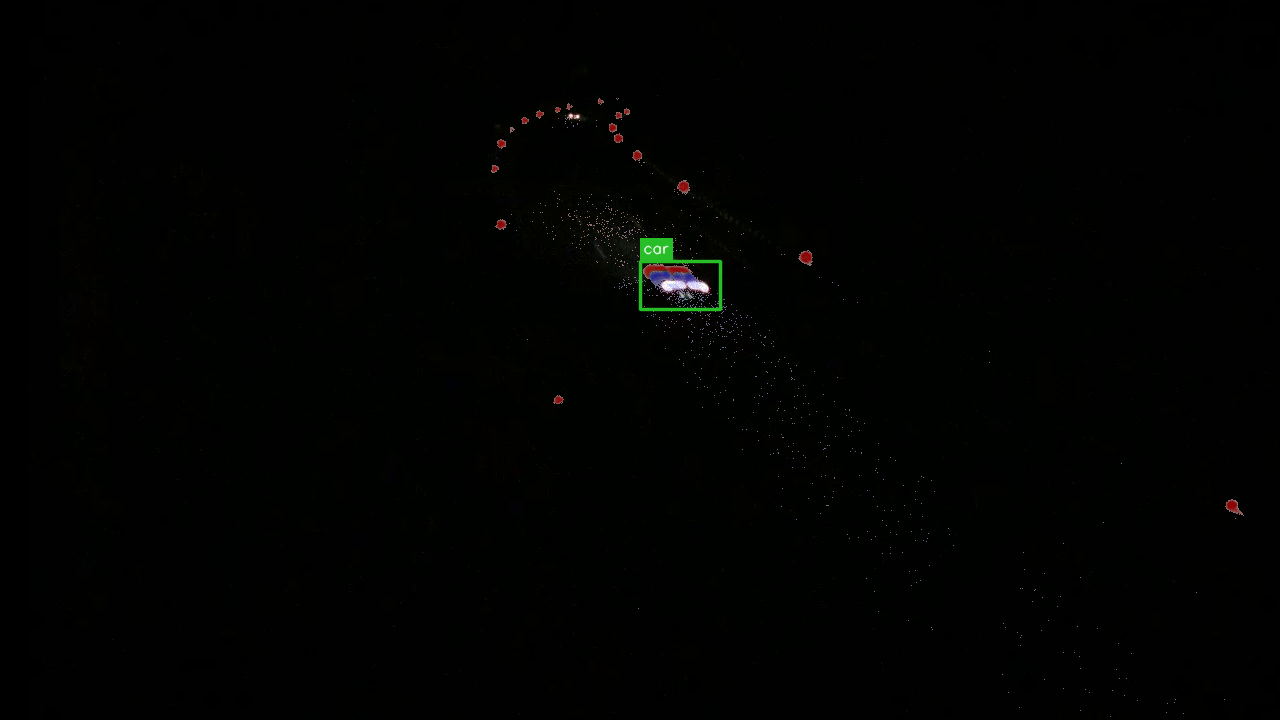}
        &
        \includegraphics[width=\linewidth]{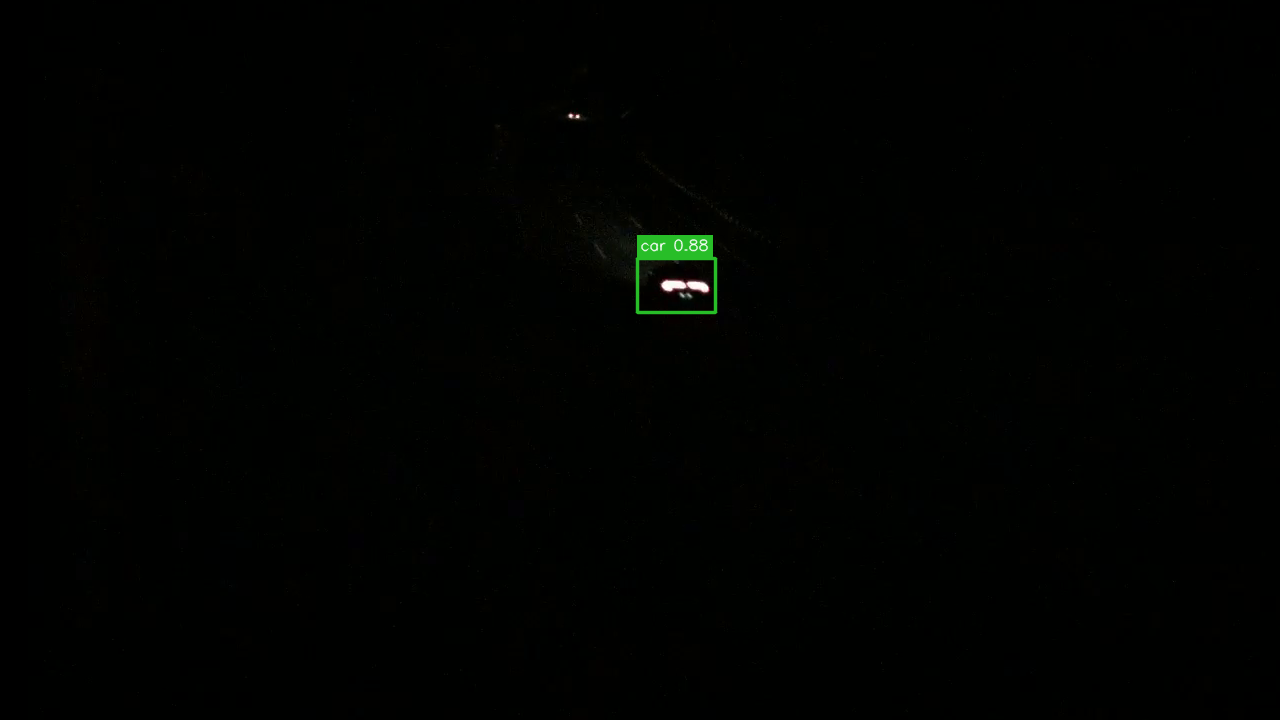}
        &
        \includegraphics[width=\linewidth]{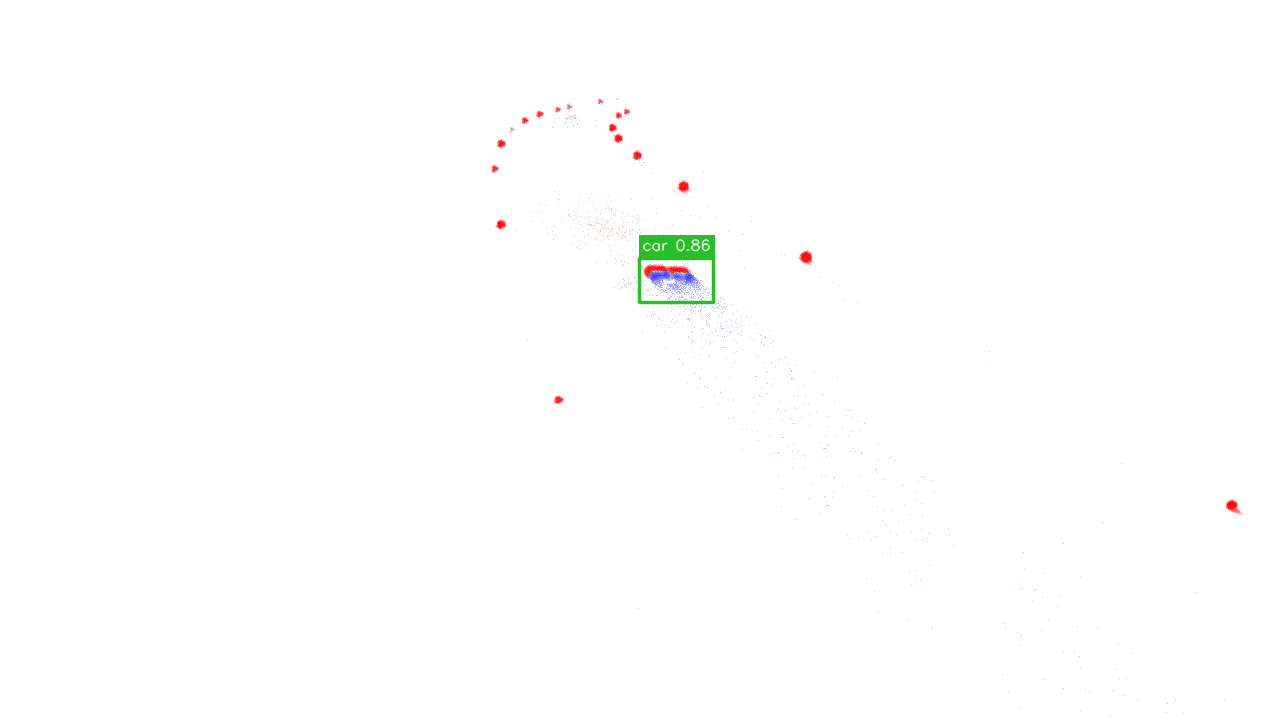}
        &
        \includegraphics[width=\linewidth]{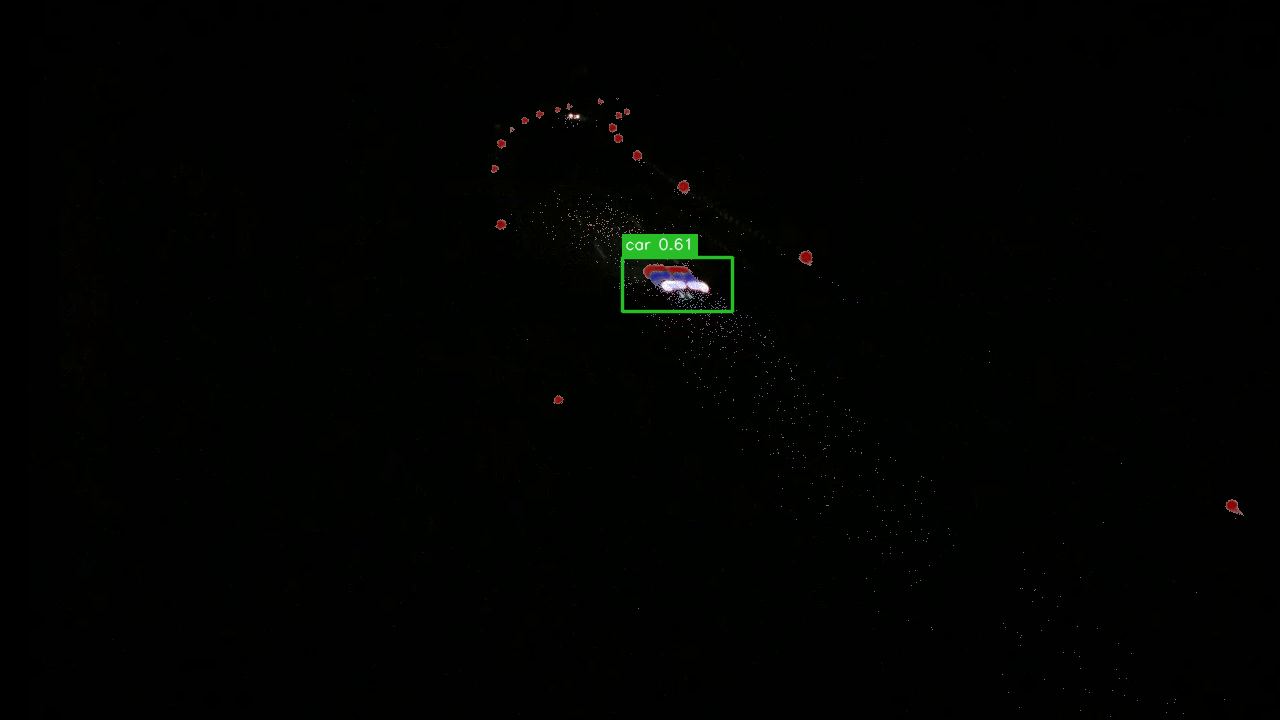}

        \\[-1pt]

    \end{tabular}

    \caption{
        Representative qualitative results on the EVHW dataset. (a) Longda Highway during daytime. (b) Longda Highway at night with road illumination. (c) Shaohui Highway at night without road illumination. The columns show ground truth, YOLO11, SAST, and RENet results, respectively.
    }
    \label{fig:qualitative_comparison}
\end{figure*}

\section{Discussion}

The benchmark results on EVHW reveal important physical and algorithmic characteristics of roadside event sensing across diverse lighting conditions. 
Table~\ref{tab:meps_day_night_comparison} shows that event rates vary across sites and lighting conditions. At Longda, the average rate decreases from 2.71 MEPS during daytime to 1.10 MEPS at night, whereas Shaohui exhibits similarly low rates of approximately 0.36 MEPS in both conditions. The qualitative examples show that vehicle headlights and associated reflections remain observable in unlit event streams even when vehicle bodies are poorly visible. Together with the detection results, these observations suggest that sparse event streams can retain useful vehicle cues under unlit highway conditions.

% As observed in Table~\ref{tab:meps_day_night_comparison}, the average event generation rate drops considerably under nighttime and unlit conditions. However, this quantitative decline does not hinder detection accuracy. In daylight scenes, static roadside cameras inevitably record background fluctuations from moving vegetation and road reflections. Under unlit nighttime conditions, the ambient background becomes completely dark and stationary, reducing background noise events to near zero. Consequently, sparse nighttime events remain concentrated around moving vehicle headlights and road reflections with high signal-to-noise ratios. For fixed-view highway monitoring, event sparsity reflects clean, motion-focused visual cues rather than information loss. 

The performance divergence among the RGB-Event fusion baselines underscores the critical impact of cross-modal architectural design under the illumination shifts. Conventional fusion frameworks largely assume balanced modality reliability and rely on static feature aggregation. When deployed in pitch-dark environments where RGB frames degrade into extreme contrast and lens flare, these designs inadvertently inject corrupted visual noise into clean event representations, causing negative transfer. In contrast, frequency-adaptive alignment methods such as FAOD show much stronger resilience, outperforming all RGB-only models overall and leading in Sparse Night-Dark scenes, though they still fall short of consistently surpassing top event-only models. These findings indicate that unlocking the full synergistic potential of RGB and event sensing requires dedicated research into reliability-aware gating, dynamic cross-modal weighting, and temporal modeling tailored for extreme lighting variations.
These findings highlight the necessity of designing reliability-aware fusion architectures that dynamically suppress degraded visual features during severe lighting shifts. Furthermore, because vehicle bodies are invisible in unlit conditions, future methods should exploit the high temporal resolution of event streams to incorporate temporal priors and continuous tracking. EVHW provides a comprehensive testbed to foster such robust roadside perception frameworks.

\section{Conclusion}

In this work, we introduced EVHW, a real-world paired RGB-Event benchmark specifically designed for fixed-view roadside highway vehicle perception. EVHW comprises 52 sessions and 297 continuous sequences, providing approximately 69K synchronized RGB frames, 257K vehicle bounding boxes, and temporal tracking IDs across diverse highway environments. Crucially, the dataset spans a wide range of operational conditions, capturing dense and sparse daytime traffic, dusk transitions, and an explicit contrast between illuminated expressways and completely unlit nighttime highways.
Comprehensive evaluations across RGB-only, Event-only, and multimodal fusion paradigms yield key empirical findings. While conventional RGB detectors degrade severely in unlit scenes, event-based methods achieve remarkable overall performance and cross-site transferability by capturing clean, motion-focused cues. In contrast, fusion baselines exhibit wide performance variations across architectures, indicating that further research is needed to consistently realize dual-modality advantages.
By providing synchronized dual-modal data, rich operational coverage, and precise annotations, EVHW establishes a rigorous testbed for evaluating all-weather roadside perception and advancing adaptive, reliability-aware multimodal architectures.

\newpage

% \section*{LLM Usage Statement}

% We used ChatGPT (OpenAI) to suggest wording revisions and improve
% clarity in the Abstract, Introduction, and experimental results
% discussion. The authors reviewed and edited the suggested wording
% and take responsibility for the final manuscript.

{
    \small
    \bibliographystyle{ieeenat_fullname}
    \bibliography{ref}
}


\end{document}